\documentclass[letterpaper, 10 pt, conference]{ieeeconf}  % Comment this line out if you need a4paper

\IEEEoverridecommandlockouts                              % This command is only needed if 
\title{\LARGE \bf High-Order Control Barrier Function Adaptation in SE(3)}

\author{Nicholas Mohammad, Nicola Bezzo
\thanks{Nicholas Mohammad and Nicola Bezzo are with the Autonomous Mobile Robots Lab (AMR Lab) and the Department of Electrical and Computer Engineering, University of Virginia, Charlottesville, VA 22903, USA 
        {\tt\small \{nm9ur, nbezzo\}@virginia.edu}}%
}%

\newcommand{\subparagraph}{}

\usepackage{graphicx}
\usepackage{epstopdf}
\usepackage{amsmath}
\usepackage{amssymb}
\usepackage{mathrsfs}
\usepackage{subfigure}
\usepackage{multirow}
\usepackage{pbox}
\usepackage{algorithm}
\usepackage{algpseudocode}
\usepackage{titlesec}
\usepackage{bm}
\usepackage{url}
\usepackage{dblfloatfix} 
\usepackage{booktabs} % for better looking tables
\usepackage{siunitx}  % for units of measure and data in tables
\usepackage{float}
\usepackage{cuted}
\usepackage{capt-of}
\usepackage[colorinlistoftodos]{todonotes}

\usepackage{algpseudocode,algorithm,algorithmicx}  
\algrenewcommand\algorithmicrequire{\textbf{Precondition:}}  
\algrenewcommand\algorithmicensure{\textbf{Postcondition:}}

\titleformat{\subsubsection}[runin] % runin places title inline
  {\itshape\normalsize}          % Normal text, normal size
  {\arabic{subsubsection})}         % Numbering format "1)"
  {.5em}                             % Space between number and title
  {}                                % No additional formatting after title

\titlespacing*{\subsubsection}{1em}{0.5em}{.5em}

\newtheorem{assumption}{Assumption}

\newtheorem{lemma}{Lemma}
\newtheorem{remark}{Remark}

\newtheorem{definition}{Definition}[section]

\newcommand{\norm}[1]{\left\lVert#1\right\rVert}
\newcommand{\xihat}{\hat{\xi}}

\renewcommand{\baselinestretch}{.94}

\expandafter\def\expandafter\normalsize\expandafter{%
    \normalsize%
    \setlength\abovedisplayskip{3pt}%
    \setlength\belowdisplayskip{6pt}%
    \setlength\abovedisplayshortskip{-5pt}%
    \setlength\belowdisplayshortskip{2pt}%
}

\usepackage{xcolor}

\begin{document}

\maketitle

% \thispagestyle{empty}
% \pagestyle{empty}
% !TEX root = ICRA2020_runtime.tex
% \vspace{-10pt}

\begin{abstract}
Safe navigation of Unmanned Aerial Vehicles (UAVs) in cluttered environments remains a challenging problem in robotics. While Model Predictive Contouring Control (MPCC) offers high-performance trajectory tracking, it often lacks rigorous safety assurances in the presence of complex obstacle geometries. Conversely, Control Barrier Functions (CBFs) can provide these formal guarantees but are restricted to simple dynamic systems. To address these challenges, we propose a High-Order Control Barrier Function (HOCBF) enabled MPCC framework that enforces safety constraints derived from a receding-horizon, swept elliptical safety corridor. To ensure feasibility across diverse obstacle geometries, we employ a Soft Actor-Critic (SAC) policy to dynamically adapt the HOCBF gain parameters at runtime. The approach is validated with extensive simulation and experimental studies on UAV navigation in cluttered environments. 

{\em Note}---Additional results and videos are available at \\\url{https://www.bezzorobotics.com/nm-cdc26}
\end{abstract}

% !TEX root = ICRA2020_runtime.tex
\section{Introduction}
Over the last decade, Unmanned Aerial Vehicles (UAVs) have seen rapid adoption across applications such as aerial delivery~\cite{ackerman2019zipline}, space exploration~\cite{giacomini2022spaceuav}, and intelligence and surveillance~\cite{kumar2025surveillance}. While significant progress has been made within each of these domains, safe operation during aggressive flight remains an open challenge. As underactuated systems with tightly coupled translational and rotational dynamics, UAVs face fundamental limitations in their ability to avoid hazardous obstacles while maintaining agility. This challenge is particularly pronounced during real-world deployments in cluttered environments such as dense forests and collapsed buildings, where achieving both safety and agility remains a key roadblock to reliable real-world deployment. 

\begin{figure}[th!]
    \centering
    \includegraphics[width=0.9\linewidth]{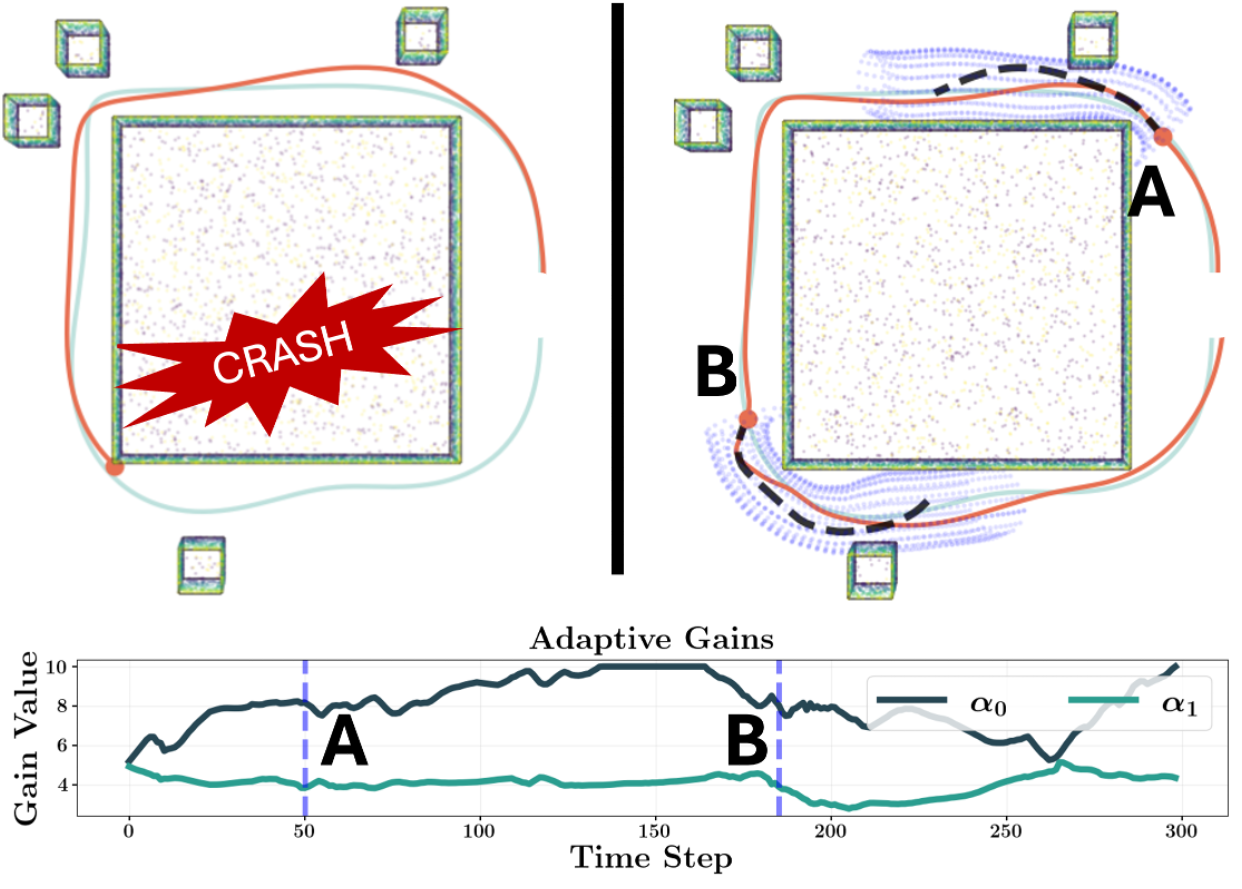}
    \caption{(Left) The generated time-optimal trajectory cuts too close to surrounding obstacles, causing a collision. (Right) Our proposed CBF-enabled MPCC framework which ensures the UAV's safety. (Bottom) CBF parameters being tuned at runtime.}
    \label{fig:intro}
    \vspace{-20pt}
\end{figure}

Modern UAV systems typically rely on a two-stage motion planning pipeline consisting of a high-level path planner and a low-level tracking controller. However, this split design is fragile: safety violations arise when the high-level planner generates trajectories too close to obstacles, or when the low-level controller fails to accurately track the desired trajectory. As illustrated in Fig.~\ref{fig:intro}, a high-level planner may generate an aggressive trajectory (light blue line) that minimizes travel time but cuts too close to surrounding obstacles. Typical path planners fail to consider real-world uncertainties such as tracking errors, model mismatch, and noise, leading to collisions. Alternatively in the case on the right in  Fig.~\ref{fig:intro}, enforcing safety at the control level by constraining the system to remain within an obstacle-free corridor around the reference path can preserve safety without sacrificing agility. 

Control Barrier Functions (CBFs) have emerged as a principled framework for enforcing safety constraints in low-level controllers by ensuring forward invariance of a safe set \cite{ames2019cbf}. While effective for low-relative-degree systems, standard CBF formulations are insufficient for UAVs operating in $SE(3)$, where position-based safety constraints are separated from the control inputs (thrusts and body rates) by several integrator chains.
% While effective for simple systems like single integrators, standard CBF formulations fail to effectively filter control inputs for more complex systems like UAVs operating in $SE(3)$, where position-based safety constraints like distance to an obstacle set are separated from the control inputs by several integrator chains. 
High Order CBFs (HOCBFs) \cite{wei2021hocbf} address this limitation by constructing a recursive set of constraints that account for the system's higher-order dynamics. Due to their formulation as input constraints, HOCBFs are naturally integrated into Optimal Control Problems (OCPs). In this work, we consider their application within a Model Predictive Contour Controller (MPCC) \cite{lam2010mpcc}, which has been demonstrated to enable high-speed trajectory tracking in $SE(3)$ by balancing tracking error and progress along the trajectory \cite{krinner2024mpcc}. 

To ensure safety, we construct a three-dimensional obstacle-free corridor around the planned trajectory and encode this region as a single HOCBF constraint within the MPCC. Building on \cite{arrizabalaga2024corridor}, the corridor is generated in a receding horizon fashion, enabling adaptation to local obstacle geometry. While this formulation provides theoretical safety guarantees, practical deployment remains challenging due to the sensitivity of HOCBF tuning gains $\bm{K}_\alpha$. These parameters govern the trade-off between safety and feasibility: small gains produce overly restrictive control inputs, while large gains enable aggressive flight but risk safety violations and solver infeasibility. 
% This challenge is exacerbated in UAV systems, where variations in velocity, trajectory curvature, and complex obstacle geometries induce rapidly changing safety requirements. 
To address this, we propose a Soft Actor-Critic (SAC) \cite{haarnoja2019sac, mohammad2025cdc} framework to adapt HOCBF gains online within the MPCC. The learned policy adapts the safety parameters as the UAV maneuvers through the environment, enabling a context-aware balance between safety and agility during operation (bottom plot in Fig.~\ref{fig:intro}). This scenario is discussed further in Sec.~\ref{sec:results}.

This paper presents two main contributions: 1) a receding-horizon, corridor-based HOCBF formulation in $SE(3)$ tailored to the UAV dynamics, which ensures the system remains within a safety corridor around the reference trajectory and 2) an adaptive, HOCBF-enabled MPCC framework that leverages SAC to dynamically tune HOCBF gains, enabling safe and agile flight in cluttered environments. 

%!TEX root = ICRA2020_runtime.tex
% \vspace{2pt}
\section{Related Work} \label{sec:rel_lit}
As computation continues to improve, Model Predictive Control (MPC) has become increasingly viable for onboard deployment in UAV systems, particularly for trajectory tracking in $SE(3)$ \cite{sun2022mpcstudy}. Among these approaches, Model Predictive Contour Control (MPCC) has emerged as an effective framework for agile trajectory tracking, allowing the controller to regulate progression along a geometric path rather than adhering to a predefined time allocation \cite{lam2010mpcc, romero2022mpcc}. This flexibility enables improved handling of disturbances and dynamically infeasible trajectories by slowing progression along the path to reduce tracking error. However, MPCC alone does not provide formal safety guarantees in the presence of obstacles. 

To address safety, Control Barrier Functions (CBFs), grounded in set invariance theory \cite{nagumo1942invariance}, provide a principled framework for enforcing forward invariance of safe sets \cite{ames2019cbf}. CBFs have been successfully integrated into MPC formulations in both continuous \cite{son2019cbfcontinuous} and discrete-time settings \cite{zeng2021discretecbfmpc, abdi2024discretempc}. Within trajectory tracking frameworks such as MPCC, safety is often defined using the minimum distance to nearby obstacles. While intuitive, this metric introduces numerical challenges due to non-smooth gradients that arise when the identity of the closest obstacle changes \cite{singletary2021cbfpotential, mohammad2025saccbf}.
% Based on set invariance \cite{nagumo1942invariance}, Control Barrier Functions (CBFs) offer a formal method for safety verification in control paradigms and are becoming increasingly popular in the literature \cite{ames2019cbf}. Several works have investigated using CBFs within MPC frameworks in both continuous \cite{son2019cbfcontinuous} and discrete \cite{zeng2021discretecbfmpc, abdi2024discretempc} time. Specifically within the context of MPCC, the safety metric is often based on the minimum distance to nearby obstacles. Many CBF approaches define safety constraints based on this metric \cite{singletary2021cbfpotential, mohammad2025saccbf}. However, this metric is numerically non-smooth due to the discontinuous gradients as the closest obstacle in an environment changes. 

While CBFs are effective for enforcing safety, their application to higher-order nonlinear systems such as UAVs can be challenging. High-Order Control Barrier Functions (HOCBFs) extend the CBF framework to systems with higher relative degree \cite{wei2021hocbf}. Prior work has incorporated HOCBFs within MPC for obstacle avoidance \cite{sun2022mpcstudy, liu2023iterativecbf}, though these approaches typically rely on simple distance-based constraints to nearby obstacles and thus inherit the non-smooth gradient limitation. Other works, such as \cite{xu2018teleop}, apply HOCBFs to UAV systems but focus on simplified dynamics and do not focus on trajectory tracking. 

A key limitation across both CBF and HOCBF-based methods is their sensitivity to the selection of gain parameters within the safety barrier constraints. Gains that perform well in one environment may lead to infeasibility or overly conservative behavior in another, particularly in cluttered environments. This challenge is further exacerbated in the HOCBF case due to the increased number of parameters and their complex relationship with solver feasibility. 
% While CBFs work well to keep a system within a specified safe set, they are often limited to simple, low-order systems. To address this, High-Order Control Barrier Functions (HOCBFs) have been introduced \cite{wei2021hocbf}. \cite{sun2022mpcstudy, liu2023iterativecbf} both use the HOCBFs within an MPC for obstacle avoidance, but again use the simple distance to obstacle constraint, which only handles simple geometry. \cite{xu2018teleop} use the HOCBF for safe teleoperation, but use a small-angle approximation of the drone and don't focus on trajectory tracking or obstacle avoidance. 
% While all of these CBF and HOCBF approaches have demonstrated promising results, the sensitivity of the approaches to the parameters present in the safety constraints make these applications difficult to generalize. A parameterization in one environment will likely not work in all other environments, a problem which is even worse with the HOCBF. To address this, we extend our prior Soft Actor-Critic-based adaptation framework \cite{mohammad2025cdc}, originally designed for traditional CBFs in $SE(2)$, to the proposed HOCBF-enabled MPCC in $SE(3)$, enabling dynamics adjustment of the HOCBF constraints generated by the safe corridor at runtime. 

To address this limitation, we extend our Soft Actor-Critic (SAC)-based adaptation framework \cite{mohammad2025cdc}, originally developed for CBFs in $SE(2)$, to the HOCBF setting within an MPCC framework in $SE(3)$. The proposed approach enables real-time adaptation of HOCBF gains based on the local environment, improving robustness across diverse environments. 

To the best of our knowledge, the proposed approach is the first to combine a SAC-based HOCBF safety mechanism onto an MPCC in $SE(3)$ for safe UAV trajectory tracking. 

\section{Preliminaries}\label{sec:preliminaries}
In this section, we provide a background on UAV dynamics and High-Order Control Barrier Functions (HOCBFs).

\subsection{UAV Dynamics}
\begin{figure}[th!]
    \vspace{-20pt}
    \centering
    \includegraphics[width=0.8\linewidth]{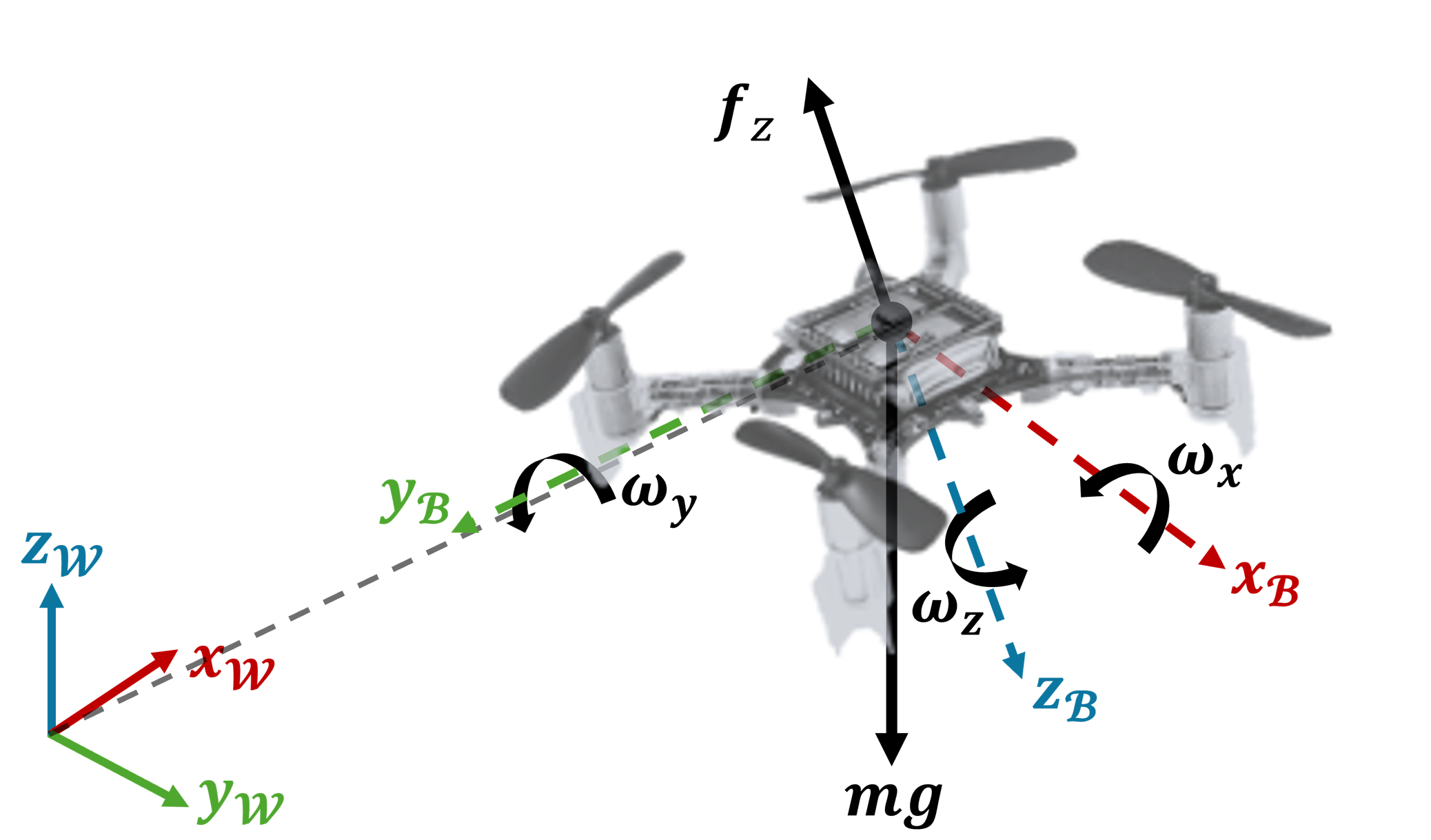}
    \caption{Drone Model}
    \label{fig:drone_model}
    \vspace{-5pt}
\end{figure}

The UAV is modeled as a rigid body operating in a world frame $\mathcal{W} = \{\bm{x}_\mathcal{W}, \bm{y}_\mathcal{W}, \bm{z}_\mathcal{W}\}$ with a body-fixed frame 
$\mathcal{B} =
 \{\bm{x}_\mathcal{B}, \bm{y}_\mathcal{B}, \bm{z}_\mathcal{B}\}$, where $\bm{z}_\mathcal{B}$ points downward along the thrust axis (see Fig.~\ref{fig:drone_model}). The state vector $\bm{x}=[\bm{p}^T, \bm{v}^T, \bm{q}^T]^T \in \mathbb{R}^{10}$, where $\bm{p}=[x, y, z]^T \in \mathbb{R}^3$ is the position expressed in $\mathcal{W}$, $\bm{v}=[v_x, v_y, v_z]^T \in \mathbb{R}^3$ is the velocity in $\mathcal{W}$, and $\bm{q} = [q_w, q_x, q_y, q_z]^T \in \mathbb{S}^3$ is the unit quaternion encoding the rotation from $\mathcal{B}$ to $\mathcal{W}$. The control input is $\bm{u}=[f_z, \bm{\omega}_{des}]^T \in \mathbb{R}^4$, where $f_z \in \mathbb{R}$ is the collective thrust along  $\bm{z}_\mathcal{B}$ and $\bm{\omega} = [\omega_x, \omega_y, \omega_z]^T \in  \mathbb{R}^3$ is the angular velocity in $\mathcal{B}$.

The dynamics of the UAV are governed by:
\begin{equation}\label{eq:uav_dynamics}
\begin{aligned}
    \dot{\bm{p}} = \bm{v}, \qquad 
    \dot{\bm{v}} = \bm{g} - \frac{f_z}{m}\bm{R}(\bm{q}) \bm{z}_\mathcal{B} \qquad
    % \dot{\bm{q}} &= \frac{1}{2} \Xi(\bm{q})\bm{\omega}_{des},
    \dot{\bm{q}} = \frac{1}{2} \Xi(\bm{q})\bm{\omega},
\end{aligned}
\end{equation}
where $\bm{g} = [0, 0, -g]^T$ is the gravity vector, $\bm{R}(\bm{q}) : \mathbb{S}^3 \rightarrow SO(3)$ is the quaternion-to-rotation-matrix map, and $\Xi(\bm{q}) \in \mathbb{R}^{4\times 3}$ is defined such that $\Xi(\bm{q})\bm{\omega}=\bm{q}\odot [0 \; \bm{\omega}]^T$, where $\odot$ denotes the Hamilton quaternion multiplication. With the UAV dynamics defined, the next section discusses how to formulate HOCBFs for high-order systems like UAVs.

\subsection{High-Order Control Barrier Functions}\label{subsec:hocbf_prelim}
Consider a nonlinear, control-affine system like the UAV dynamics presented in \eqref{eq:uav_dynamics}:
\begin{equation}\label{eq:nonlinear_sys}
    \dot{\bm{x}} = f(\bm{x}) + g(\bm{x})\bm{u}
\end{equation}
where the state $\bm{x} \in \mathbb{R}^n$ and input is given by $\bm{u} \in \mathbb{R}^m$. The dynamics are defined by the locally Lipschitz continuous functions $f  : \mathbb{R}^n \to \mathbb{R}^n$ and $g : \mathbb{R}^n \to \mathbb{R}^{n \times m}$.

The safety of the system can be enforced using the forward invariance of a ``safe'' set $\mathcal{C} = \{\bm{x} \in \mathcal{X} : h(\bm{x})\geq 0\}$, where $h(\bm{x})$ is referred to as the Control Barrier Function (CBF).
\begin{definition}[Forward Invariance]
The set $\mathcal{C}$ is forward invariant if, for every initial condition $\bm{x}_0 \in \mathcal{C}$, the solution $\bm{x}_t$ of \eqref{eq:nonlinear_sys} satisfies $\bm{x}_t \in \mathcal{C}$ $\forall t \geq 0$. 
\end{definition}
\begin{definition}[Control Barrier Function \cite{ames2019cbf}]
Let $\mathcal{C} \subseteq \mathcal{X}$ define the 0-super-level set of a continuously differentiable function $h : \mathcal{X} \rightarrow \mathbb{R}$, then $h(\bm{x})$ is a CBF for the system in \eqref{eq:nonlinear_sys} if $\forall \bm{x} \in \mathcal{C}$:
\begin{equation}\label{eq:cbf_const}
    \sup_{\bm{u} \in \mathcal{U}} \Big(\underbrace{L_fh(\bm{x}) + L_gh(\bm{x})\bm{u}}_{\dot{h}(\bm{x}, \bm{u})}\Big) \geq -\alpha_e(h(\bm{x})),
\end{equation}
where $\alpha_e \in K_\infty$ is a class-$\mathcal{K}$ function typically of the form $\alpha_e(x) = \alpha x$, $\alpha \in \mathbb{R}^+$, and $L_fh(\bm{x}), L_gh(\bm{x})$ are the Lie derivatives along $f$ and $g$ respectively.
% $L_fh(\bm{x}) =\frac{\partial h}{\partial \bm{x}}f(\bm{x}), L_gh(\bm{x}) =\frac{\partial h}{\partial \bm{x}}g(\bm{x})$ are the Lie derivatives along $f$ and $g$ respectively.
\end{definition}
% For a system described like \eqref{eq:nonlinear_sys}, $h(\bm{x})$ is a Control Barrier Function (CBF) if there exists a class-$\mathcal{K}$ function $\alpha$ such that for all $\bm{x} \in \mathcal{C}$:
% \begin{equation}\label{eq:cbf_const}
%     \sup_{\bm{u} \in \mathcal{U}} \Big(\underbrace{L_fh(\bm{x}) + L_gh(\bm{x})\bm{u}}_{\dot{h}(\bm{x}, \bm{u})} + \alpha_e(h(\bm{x}))\Big) \geq 0,
% \end{equation}
% where $\alpha_e \in K_\infty$ is a class-$\mathcal{K}$ function typically of the form $\alpha_e(x) = \alpha x$, $\alpha \in R^+$, and $L_fh(\bm{x}) =\frac{\partial h}{\partial \bm{x}}f(\bm{x}), L_gh(\bm{x}) =\frac{\partial h}{\partial \bm{x}}g(\bm{x})$ are the Lie derivatives along the vector fields defined in \eqref{eq:nonlinear_sys}. 

While the formulation in \eqref{eq:cbf_const} ensures safety where the control input directly influences the first derivative of the barrier function ($r=1$), it is insufficient for higher relative degree systems where this is no longer the case.
\begin{definition}[Relative Degree]\label{def:relative_degree}
The function $h(\bm{x})$ has relative degree $r$ with respect to the system \eqref{eq:nonlinear_sys} if:
\begin{equation}
\begin{aligned}
L_g L_f^k h(\bm{x}) &= \bm{0}_{1\times m}, \quad \forall k < r-1, \\
L_g L_f^{r-1} h(\bm{x}) &\neq \bm{0}_{1\times m}.
\end{aligned}
\end{equation}
\end{definition}

For the UAV dynamics described in \eqref{eq:uav_dynamics}, the control inputs are separated from the lower-order states by multiple integrator chains. 
% Let $r\geq 2$ denote the relative degree of the CBF $h(\cdot)$ w.r.t.\ the system dynamics \eqref{eq:nonlinear_sys}. 
Consequently, safety-critical constraints often exhibit a relative degree $r\geq 2$, resulting in  $L_gh(\bm{x})=\bm{0}_{1\times m}$. In such cases, the control input $\bm{u}$ has no direct influence over the first-order safety condition \eqref{eq:cbf_const}.

To address this, High-Order CBFs (HOCBFs) \cite{wei2021hocbf} extend the CBF framework to higher relative degree systems by requiring $h$ and its successive derivatives to remain non-negative. The associated safety sets are defined as:
\begin{equation}
    \mathcal{C}_i = \{\bm{x} \in \mathbb{R}^n : h^{(i)}(\bm{x}) \geq 0\}, 
    \quad i \in \{0, \ldots, r-1\},
\end{equation}
% \begin{equation}
%     \psi_i(\bm{x}) = \dot{\psi}_{i-1}(\bm{x})+\alpha_i(\psi_{i-1}(\bm{x})), \; i \in \{1,\cdots,r\},
% \end{equation}
and safety is guaranteed when $\bm{x} \in \bigcap_{i=0}^{r-1} \mathcal{C}_i 
\subset \mathcal{D} \subset \mathbb{R}^n$. In this work, the class-$\mathcal{K}$ 
functions are chosen as linear with constant gains $\alpha_i \in \mathbb{R}^+$.
% The notion of safety sets can be extended to HOCBF by defining the zero super-level sets for $\psi_i$: $\mathcal{C}_i=\{\bm{x}:\psi_{i-1}(\bm{x})\geq0\}, \; \forall i\in \{1, \cdots,r\}$. Given this, the HOCBF can be defined as follows:
\begin{definition}[High-Order Control Barrier Function \cite{wei2021hocbf}]
Given \eqref{eq:nonlinear_sys}, an $r$-th order differentiable function $h:\mathbb{R}^n\rightarrow\mathbb{R}$ is an HOCBF of order $r$ on $\mathcal{D}$ if $\forall \bm{x} \in \mathcal{D}$:
\begin{equation}\label{eq:hocbf_const}
    \sup_{u \in \mathcal{U}} \Big(
    \underbrace{L_f^rh(\bm{x})+L_gL_f^{r-1}h(\bm{x})\bm{u}}_{h^{(r)}(\bm{x}, \bm{u})}\Big)
     \geq-\bm{K}_\alpha \bm{\eta}_h(\bm{x}),
\end{equation}
where $\bm{\eta}_h(\bm{x}) = [h(\bm{x}),\ \dot{h}(\bm{x}),\ \ldots,\ 
h^{(r-1)}(\bm{x})]^T \in \mathbb{R}^r$ and $\bm{K}_\alpha = [\alpha_1, 
\ldots, \alpha_r] \in \mathbb{R}^{1\times r}$ is the vector of class-$\mathcal{K}$ 
gains.
\end{definition}

In this work, the HOCBF constraint \eqref{eq:hocbf_const} is implemented as a safety filter on top of a nominal controller to ensure forward invariance. We employ a Model Predictive Controller (MPC) as the nominal control law, which solves a finite-horizon Optimal Control Problem (OCP) at each timestep $k$ subject to the system dynamics and safety constraints. The precise formulation of the MPC and HOCBF $h(\bm{x})$ are detailed in Sec.~\ref{sec:approach}.

\section{Problem Formulation} \label{sec:problem}  

In this work, we consider a UAV as in \eqref{eq:uav_dynamics} that utilizes an MPC to track a reference contour $\bm{r}(\xi) \in \mathbb{R}^3$ generated by a motion planning policy $\Pi$. To ensure safety, the UAV utilizes an onboard depth sensor to produce a time-varying pointcloud $\mathcal{P}_t = \{\bm{p}_j\}_{j=1}^M$ from perceived obstacles.
% Control is performed using the MPC formulation in \eqref{eq:mpc_formulation}, which we denote compactly as a controller $\Lambda(\cdot;\bm{\lambda})$, where $\bm{\lambda}$ denotes the controller parameterization, including cost-function weights (e.g., $\bm{Q}, \bm{W}$), constraint bounds on the state and input sets $\mathcal{X}$ and $\mathcal{U}$, and any other fixed MPC design parameters.

Because $\bm{r}$ is typically optimized for traversal time, the resulting trajectories often involve aggressive maneuvers that approach $\mathcal{P}_t$, increasing collision risk. To ensure safety, the MPC incorporates the HOCBF constraint~\eqref{eq:hocbf_const}, allowing the controller to deviate from $\bm{r}$ when necessary. However, the efficacy of the HOCBF depends crucially on the class-$\mathcal{K}$ parameters $\bm{K}_\alpha$, which govern the tradeoff between safety and tracking performance. Fixed gains tuned a priori often result in excessive conservatism or deadlocks in sparse environments, while being insufficiently cautious in cluttered ones. To address this, $\bm{K}_\alpha$ must be adapted dynamically based on the current environment and system state.

\textit{Problem 1 (Adaptive Safe Contour Control in $SE(3)$):} Given a HOCBF-enabled MPC for the UAV model in \eqref{eq:uav_dynamics}, find an adaptation policy $\pi_\theta(\cdot | \bm{s}_t)$ that adjusts $\bm{K}_\alpha$ in real-time, where the observation $\bm{s}_t$ captures relevant environment and system information. The policy should ensure the UAV tracks $\bm{r}$ while maintaining safety with respect to $\mathcal{P}_t$.

In the following sections, we discuss in detail both the design of our HOCBF-enabled MPC, along with the construction of the reinforcement learning-based policy $\pi_\theta$ for adapting $\bm{K}_\alpha$.
\section{Methodology}\label{sec:approach}
\begin{figure}[th!]
    \centering
    \includegraphics[width=0.98\linewidth]{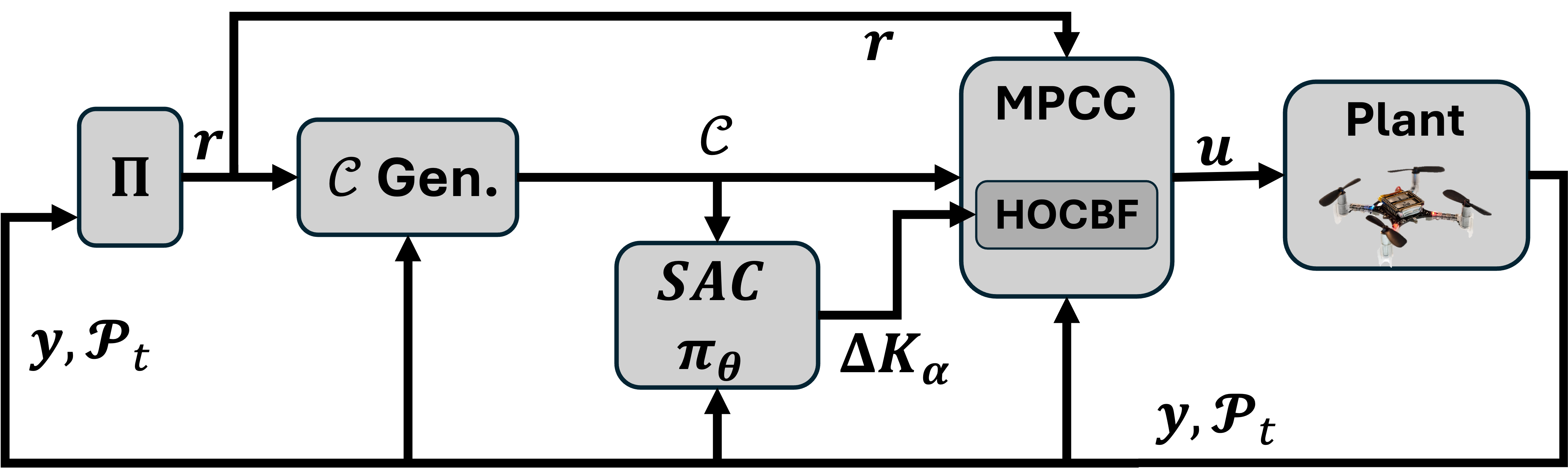}
    \vspace{-5pt}
    \caption{Block Diagram of the proposed approach.}
    \label{fig:block_diagram}
    \vspace{-10pt}
\end{figure}

We propose a framework that augments the MPCC control paradigm with a free-space, corridor-based HOCBF scheme in $SE(3)$. This approach improves the safety of the MPCC in cluttered environments while eliminating the need for manual tuning of the HOCBF gains $\bm{K}_\alpha$. The proposed control system architecture is illustrated in Fig.~\ref{fig:block_diagram}. A high level motion-planning policy $\Pi$ generates an obstacle-free, arc-length parameterized contour $\bm{r}(\cdot)$ starting at the current state $\bm{x}_t$ using the sensed pointcloud $\mathcal{P}_t$. This contour is passed to a safety corridor generation algorithm inspired by \cite{arrizabalaga2024corridor}, which constructs the safe set $\mathcal{C}$ as an elliptical swept volume around $\bm{r}$. This corridor serves as an HOCBF constraint \eqref{eq:hocbf_const} within the MPCC.

However, HOCBFs are difficult to tune in general, and suboptimal gain selections can lead to overly conservative or overly aggressive behavior. To prevent this, we extend our prior work \cite{mohammad2025cdc} to $SE(3)$ by training a SAC-based policy $\pi_\theta$ offline to adapt the gains $\bm{K}_\alpha$ in \eqref{eq:hocbf_const} based on predicted values of $h^{(r)}(\cdot), \bm{\eta}_h(\cdot)$. The following sections detail our framework, starting with contour generation.

\subsection{Contour Generation}\label{subsec:traj_gen}
% In this work it is assumed that the contour $\bm{r}(\xi)\in \mathbb{R}^3$ being tracked by the system in \eqref{eq:nonlinear_sys} is parameterized by arc length $\xi$. The contour is constructed from the output of a motion planning policy $\Pi$ which provides a $C^2$ time-parameterized trajectory $\bm{r}(t)$. $C^2$ continuity ensures well-defined tangent and curvature information, which is essential for the MPCC formulation and corridor construction. The original curve $\bm{r}(t)$ is sampled at constant arc-length intervals $\Delta \xi$ using a bisection method \cite{romero2022mpcc} and fit to cubic Be\'zier segments to yield $\bm{r}(\xi)$.

\begin{figure}[th!]
    \centering
     \subfigure[]{\includegraphics[width=0.48\linewidth]{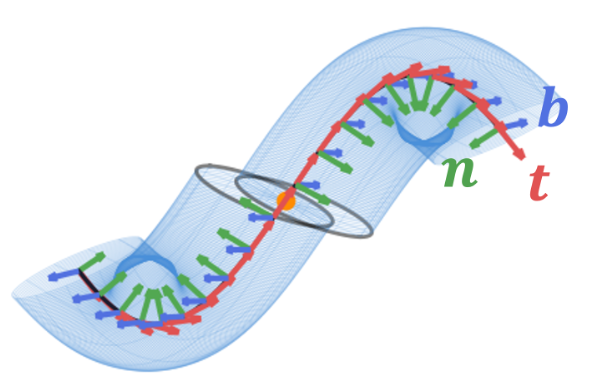}\label{fig:frenet_frame}}
     \subfigure[]{\includegraphics[width=0.48\linewidth]{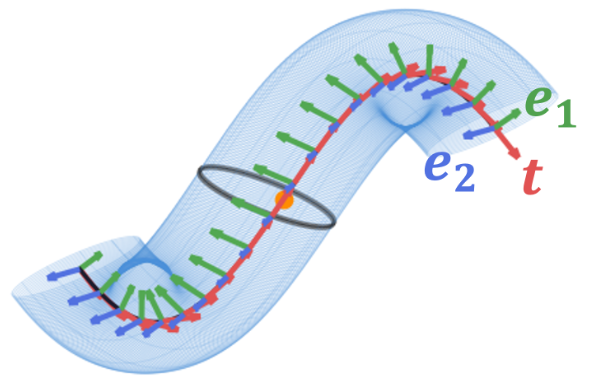}\label{fig:bishop_frame}}
    \caption{(a) Frenet-Serret vs (b) Bishop frames for swept volumes}
    \label{fig:frenet_vs_bishop}
    \vspace{-15pt}
\end{figure}

% With $\bm{r}(\xi)$ defined, we require a coordinate frame along the curve for both the MPCC formulation and corridor generation. The classical choice is the Frenet-Serret frame~\cite{gray2006geometry}, which defines the tangent ($\bm{t}_r$), normal ($\bm{n}_r$), and binormal ($\bm{b}_r$) vectors in $\mathbb{R}^3$ as (see Fig.~\ref{fig:frenet_frame}):
The system tracks a $C^2$-continuous contour $\bm{r}\in\mathbb{R}^3$ parameterized by arc length $\xi$. This contour is generated by sampling a time-parameterized trajectory $\bm{r}(t)$ at constant intervals $\Delta\xi$ via bisection and fitting cubic B\'ezier segments \cite{romero2022mpcc}. To define the system state relative to the path, a coordinate frame is required. The classical Frenet-Serret frame defines a basis $\{\bm{t}_r, \bm{n}_r, \bm{b}_r\}$ from the tangent, normal, and binormal vectors respectively:
\begin{equation}\label{eq:frenet_serret}
    \bm{t}_r(\xi) = \dot{\bm{r}}(\xi), \; 
    \bm{n}_r(\xi) = \frac{\dot{\bm{t}}_r(\xi)}{\norm{\dot{\bm{t}}_r(\xi)}_2}, \; \bm{b}_r(\xi) = \bm{t}_r(\xi) \times \bm{n}_r(\xi).
\end{equation}
However, the frame is singular wherever curvature $\norm{\dot{\bm{t}}_r(\xi)}_2 = 0$. At such inflection points, the basis undergoes a discrete $180^\circ$ rotation, causing discontinuities in the swept volume (Fig.~\ref{fig:frenet_frame}).
% (see Fig.~\ref{fig:frenet_frame}) that lead to numerical and solver instability.
% is singular wherever $\norm{\dot{\bm{t}}_r(\xi)}_2 = 0$, such as at the inflection point marked in Fig.~\ref{fig:frenet_frame}. Consequently, this singularity causes a discrete $180^\circ$ rotation of the basis, resulting in a discontinuity in the illustrated swept volume corridor (highlighted by the misaligned black cross-sections in Fig.~\ref{fig:frenet_frame}). For optimization-based control, this discontinuity introduces numerical instability, often leading to solver infeasibility.

We resolve this by adopting the rotation-minimizing Bishop frame~\cite{bishop1975rmf}, $\mathcal{F}=\{\bm{t}_r, \bm{e}_1, \bm{e}_2\}$, shown in Fig.~\ref{fig:bishop_frame}. Starting from an initial orthogonal basis at $\xi_0$, the normal vectors $\bm{e}_1, \bm{e}_2$ are propagated via \textit{parallel transport}, applying the minimal rotation required to align consecutive tangents $\bm{t}_r(\xi_i)$. This construction eliminates the Frenet-Serret singularity, yielding a smooth, consistent orthonormal basis through inflection points. This formulation enables a numerically stable representation of the UAV's state relative to the reference trajectory, serving as the geometric foundation for the MPCC formulation described in the following section.
% To resolve this, we adopt the rotation-minimizing Bishop frame~\cite{bishop1975rmf}, $\mathcal{F}$, shown in~Fig.~\ref{fig:bishop_frame}. The frame $\{\bm{t}_r, \bm{e}_1, \bm{e}_2\}$ consists of the same tangent vector $\bm{t}_r(\xi)$ as in \eqref{eq:frenet_serret}, and two normal vectors $\bm{e}_1(\xi), \bm{e}_2(\xi)$ constructed via \textit{parallel transport}. The process starts by selecting an $\bm{e}_1(\xi_0)$ orthogonal to $\bm{t}_r(\xi_0)$, forming an initial orthogonal basis with $\bm{e}_2(\xi_0)=\bm{t}_r(\xi_0)\times \bm{e}_1(\xi_0)$. This basis is then propagated by applying the minimal rotation $\bm{R}_t$ required to align consecutive tangent vectors $\bm{t}_r(\xi_i)$ and $\bm{t}_r(\xi_{i+1})$. This construction eliminates the Frenet-Serret singularity, yielding a smooth, consistent swept volume through the inflection point (Fig.~\ref{fig:bishop_frame}). By providing a continuous orthonormal basis along the entire path, the Bishop frame $\mathcal{F}$ enables a numerically stable representation of the system's state relative to the reference trajectory, serving as the geometric foundation for the MPCC formulation described in the following section.

\subsection{Model Predictive Contour Control}\label{subsec:mpcc}
The objective in MPCC is to control the UAV along a contour $\bm{r}(\xi)$ while simultaneously maximizing progress and minimizing path deviation. The tracking error is referred to as the \textit{contour error} $\epsilon^c$, which is the minimum distance from the UAV position $\bm{p}$ to the contour:
\begin{equation}
    \epsilon^c = \min_{\xi \in \left[0, s_r\right]} \norm{\bm{p} - \bm{r}(\xi)}_2,
\end{equation}
where $s_r$ is the total arc length of $\bm{r}(\cdot)$. However, since this definition of $\epsilon^c$ is itself an optimization problem, it cannot be used directly within the OCP. 

\begin{figure}[th!]
    \centering
    \includegraphics[width=0.7\linewidth]{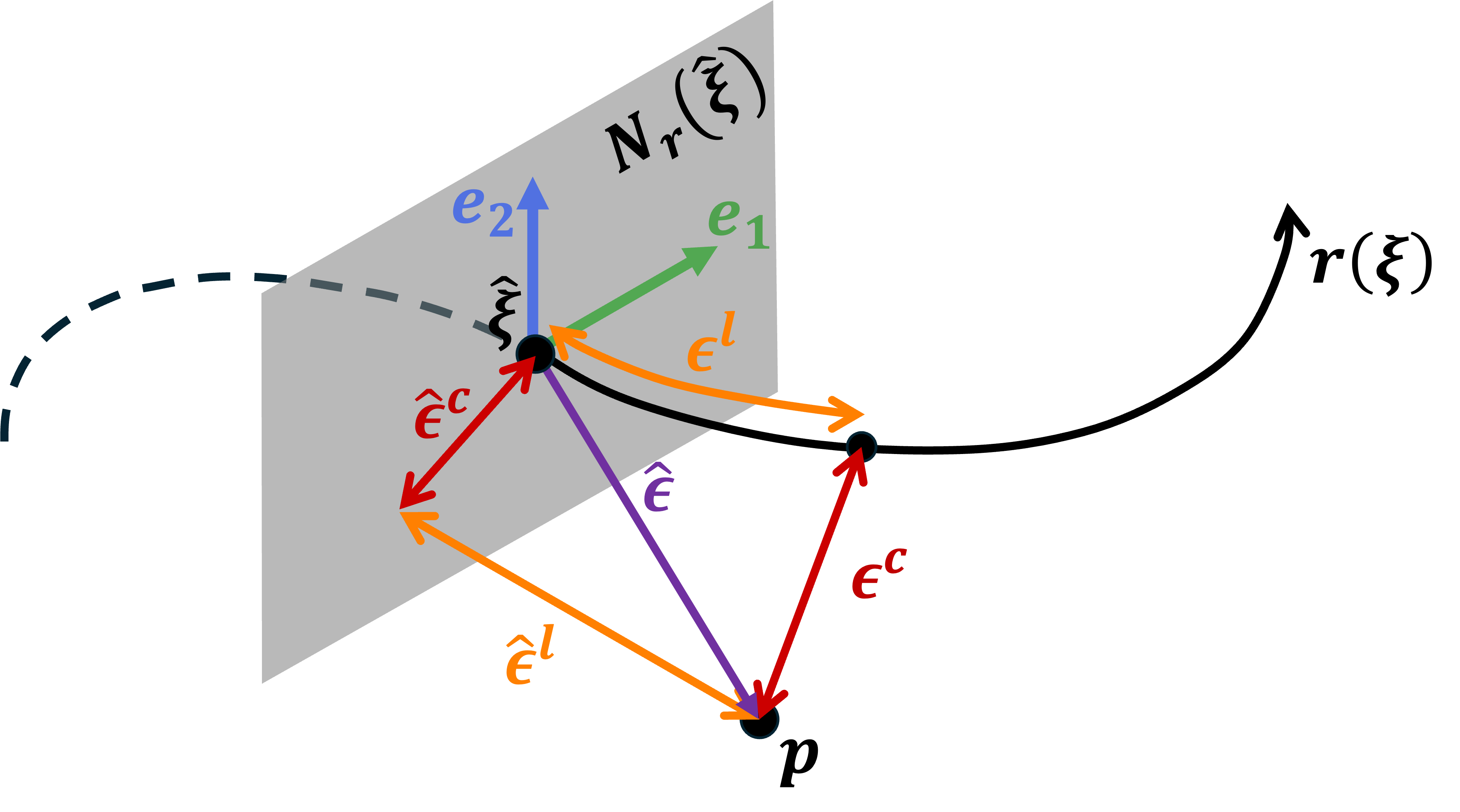}
    \caption{Illustration of MPCC contour and lag errors.}
    \label{fig:mpcc_illustration}
    \vspace{-10pt}
\end{figure}

To approximate this error in real time, a virtual progress state term $\xihat$ is introduced, governed by the dynamics $\dot{\xihat} = \nu$, where the virtual speed $\nu \in [0, \nu^+]$ is a control input. We then quantify the deviation by projecting the approximate position error $\hat{\bm{\epsilon}}(\bm{p}, \xihat)=\bm{p}-\bm{r}(\xihat)$ onto the Bishop frame $\mathcal{F}$ introduced in Sec.~\ref{subsec:traj_gen}. Since $\{\bm{t}_r, \bm{e}_1, \bm{e}_2\}$ forms an orthonormal basis for $\mathbb{R}^3$, the tracking error can be decomposed into a \textit{lag error} $\hat{\epsilon}^l$ along the tangent and the contour error $\bm{\epsilon}^c$ within the normal plane:
\begin{align}
    \hat{\epsilon}^l(\bm{p},\xihat) &= \bm{t}_r^T(\xihat)\hat{\bm{\epsilon}}(\bm{p},\xihat), \\
    \hat{\bm{\epsilon}}^c(\bm{p},\xihat) &= \bm{N}_r^T(\xihat)\hat{\bm{\epsilon}}(\bm{p},\xihat), \label{eq:contour_error}
\end{align}
where $\bm{N}_r(\xi)=[\bm{e}_1(\xi) \; \bm{e}_2(\xi)] \in \mathbb{R}^{3 \times 2}$ acts as the orthogonal projector onto the normal plane (see Fig.~\ref{fig:mpcc_illustration}).

As established in \cite{lam2010mpcc}, the accuracy of this approximation is coupled to the lag error: when the controller maintains $\epsilon^l \approx 0$, the virtual parameter $\xi$ remains a high-fidelity proxy for the true closest point $\xi^*$, and the projected deviation accuracy represents the true contour error. 
We define the MPCC augmented state $\bm{z}=[\bm{x}^T, \xihat, \nu]^T$ and control input $\bm{\mu}=[\bm{u}^T, \dot{\nu}]^T$. To ensure smooth traversal, path progress is modeled as a second-order system where $\dot{\nu}$ represents virtual acceleration. The error vector in the Bishop frame is defined as $\bm{\epsilon}_\mathcal{F}(\bm{z})=[\left(\hat{\bm{\epsilon}}^c(\bm{z})\right)^T \; \hat{\epsilon}^l(\bm{z})]^T$, allowing the objective to independently penalize lateral deviation while rewarding progress $\nu$. The resulting OCP is:
% \begin{subequations}\label{eq:mpcc_ocp}
% \begin{align}
% \underset{\bm{X}_k, \bm{U}_k, \hat{\bm{\xi}}_k, \bm{\nu}_k, \dot{\bm{\nu}}_k}{\min} \quad 
%     & \bm{\epsilon}_\mathcal{F}(\bm{z}_{N\mid k})^T
%     \bm{Q}\,
%     \bm{\epsilon}_\mathcal{F}(\bm{z}_{N \mid k}) \nonumber \\
%     + & \sum_{i=0}^{N-1} \Bigg[
%     \bm{\epsilon}_\mathcal{F}(\bm{z}_{i \mid k})^T
%     \bm{Q}\,
%     \bm{\epsilon}_\mathcal{F}(\bm{z}_{i \mid k}) \nonumber \\
%     & +
%     \begin{bmatrix}
%     \Delta \bm{u}_{i|k} \\
%     \Delta \nu_{i|k}
%     \end{bmatrix}^{T}
%     \bm{W}
%     \begin{bmatrix}
%     \Delta \bm{u}_{i|k} \\
%     \Delta \nu_{i|k}
%     \end{bmatrix} - q_\nu \nu_{i|k} 
%     \Bigg] \label{eq:mpcc_cost} \\
% \text{subject to} \nonumber \\
%     & \bm{x}_{0|k} = \bm{x}_k, \\
%     & \bm{x}_{i+1|k} = f_d(\bm{x}_{i|k}) + g_d(\bm{x}_{i|k})\bm{u}_{i|k}, \\
%     & \xihat_{i+1|k} = \xihat_{i|k} + \nu_{i|k}\Delta t, \\
%     & \nu_{i+1|k} = \nu_{i|k} + \dot{\nu}_{i|k}\Delta t, \label{eq:progress_dynamics} \\
%     % & \dot{V}(\bm{x}_{i|k}, \bm{u}_{i|k}) + \psi V(\bm{x}_{i|k}) \leq \delta_i, 
%         % \label{eq:mpcc_clf_const} \\
%     & h^{(r)}(\bm{z}_{i|k}, \bm{u}_{i|k}) \geq 
%         -\bm{K}_\alpha \bm{\eta}_h(\bm{z}_{i|k}),
%         \label{eq:mpcc_cbf_const} \\
%     & \xihat_{i|k} \in [0, s_r], \quad \nu_{i|k} \in [0, \nu^+], \\
%     & \bm{x}_{i|k} \in \mathcal{X}, \\
%     & \bm{u}_{i|k} \in \mathcal{U}, \quad \dot{\nu}_{i|k} \in [0, \dot{\nu}^+],
% \end{align}
% \end{subequations}
\begin{subequations}\label{eq:mpcc_ocp}
\begin{align}
\underset{\bm{z}_{i\mid k}, \bm{\mu}_{i\mid k}}{\min} \quad 
    & \bm{\epsilon}_\mathcal{F}(\bm{z}_{N\mid k})^T
    \bm{Q}\,
    \bm{\epsilon}_\mathcal{F}(\bm{z}_{N \mid k}) -q_\nu \nu_{N \mid k} \nonumber \\
    + & \sum_{i=0}^{N-1} \Bigg[
    \bm{\epsilon}_\mathcal{F}(\bm{z}_{i \mid k})^T
    \bm{Q}\,
    \bm{\epsilon}_\mathcal{F}(\bm{z}_{i \mid k}) - q_\nu \nu_{i|k} 
    \Bigg] \nonumber \\
    + & \sum_{i=0}^{N-2} 
    \Delta\bm{\mu}_{i\mid k}^T
    \bm{W}
    \Delta\bm{\mu}_{i \mid k} \label{eq:mpcc_cost} \\
\text{subject to} \nonumber \\
    & \bm{z}_{0|k} = \bm{z}_k, \\
    & \bm{z}_{i+1|k} = f_d(\bm{z}_{i|k}) + g_d(\bm{z}_{i|k})\bm{\mu}_{i|k}, \\
    % & \xihat_{i+1|k} = \xihat_{i|k} + \nu_{i|k}\Delta t, \\
    % & \nu_{i+1|k} = \nu_{i|k} + \dot{\nu}_{i|k}\Delta t, \label{eq:progress_dynamics} \\
    % & \dot{V}(\bm{x}_{i|k}, \bm{u}_{i|k}) + \psi V(\bm{x}_{i|k}) \leq \delta_i, 
        % \label{eq:mpcc_clf_const} \\
    & \ddot{h}(\bm{z}_{i|k}, \bm{\mu}_{i|k}) \geq 
        -\bm{K}_\alpha \bm{\eta}_h(\bm{z}_{i|k}, \bm{\mu}_{i|k}),
        \label{eq:mpcc_cbf_const} \\
    % & \xihat_{i|k} \in [0, s_r], \quad \nu_{i|k} \in [0, \nu^+], \\
    & \bm{z}_{i|k} \in \mathcal{X} \times [0, s_r] \times [0, \nu^+], \\
    & \bm{\mu}_{i|k} \in \mathcal{U} \times [0, \dot{\nu}^+]
    % , \quad \dot{\nu}_{i|k} \in [0, \dot{\nu}^+],
\end{align}
\end{subequations}
where $\Delta t$ is the MPCC sampling time, $\Delta \bm{\mu}_{i\mid k}=\bm{\mu}_{i+1\mid k}-\bm{\mu}_{i\mid k}$. $\bm{Q}=\mathrm{diag}(q_c, q_c, q_l) \in S^3_{++}$ and $\bm{W} \in S_{++}^{m+1}$ are positive-definite weighting matrices.
% the set $\mathcal{Z}$ enforces physical limits and box constraints on state variables $\bm{x} \in \mathcal{X}$, $\xi \in [0, s_r]$ and $\nu \in [0, \nu^+]$, and similarly for $\mathcal{M}$ with the inputs $f_z, \bm{\omega}, \dot{\nu}$. 
% Safety is enforced via the HOCBF constraint \eqref{eq:mpcc_cbf_const} of relative degree $r=2$, which enforces that the UAV remains within $\mathcal{C}$. In the following section we prove that this is the case. 
\begin{assumption}\label{ass:lag_error}
    The MPCC cost weight $\bm{Q}$ is tuned such that $q_l \gg q_c$, $q_l, q_c \in \mathbb{R}^+$ ensuring  $\hat{\epsilon}^l \approx 0$ throughout the horizon. Under this condition,  $\hat{\xi} \approx \xi^*$ and the MPCC formulation remains valid.
\end{assumption}

% In this formulation, path progress is modeled as a second-order system \eqref{eq:progress_dynamics} via the virtual acceleration $\dot{\nu}$ to ensure smooth traversal, while the term $q_v\nu_{i\mid k}$ incentivizes velocity along the contour. Safety is maintained via the HOCBF constraint \eqref{eq:mpcc_cbf_const}, which enforces that the UAV remains within the safe corridor $\mathcal{C}$ at every stage of the horizon. For the remainder of this work, the hat notation ($\hat{\cdot}$) on approximate quantities is omitted for notational simplicity. 
% In the following section we describe the HOCBF formulation and safety corridor construction required for the constraint in \eqref{eq:mpcc_cbf_const}.
The HOCBF constraint in \eqref{eq:hocbf_const} is of relative degree $r=2$ with respect to $h(\cdot)$, ensuring the UAV remains within $\mathcal{C}$. The formalization of $h(\cdot)$ and the proof of this relative degree condition are presented in the following section.

% The HOCBF constraint \eqref{eq:mpcc_cbf_const}, written in a compact but  equivalent form to \eqref{eq:hocbf_const}, enforces that the UAV remains  within the safe corridor $\mathcal{C}$ throughout the horizon,  the details of which are presented in the following section. For the remainder of the paper, the hat notation $\hat{\cdot}$ on approximate quantities $\xihat$, $\hat{\epsilon}^c$, and $\hat{\epsilon}^l$ is dropped for notational simplicity. 

% The progress $\xi$ is modeled as a second order system in \eqref{eq:mpcc_cost} to ensure progress along $\bm{r}$ is smooth, and to lineup with the second-order, double integrator dynamics used in this work. In the following section we describe the CLF and CBF formulations from \eqref{eq:mpcc_cbf_const} and \eqref{eq:mpcc_clf_const}. 

\subsection{CBF Formulation for MPCC}
\subsubsection{CBF Formulation:} 
\begin{figure*}[t!]
    \centering
     \subfigure[]{\includegraphics[width=0.26\linewidth]{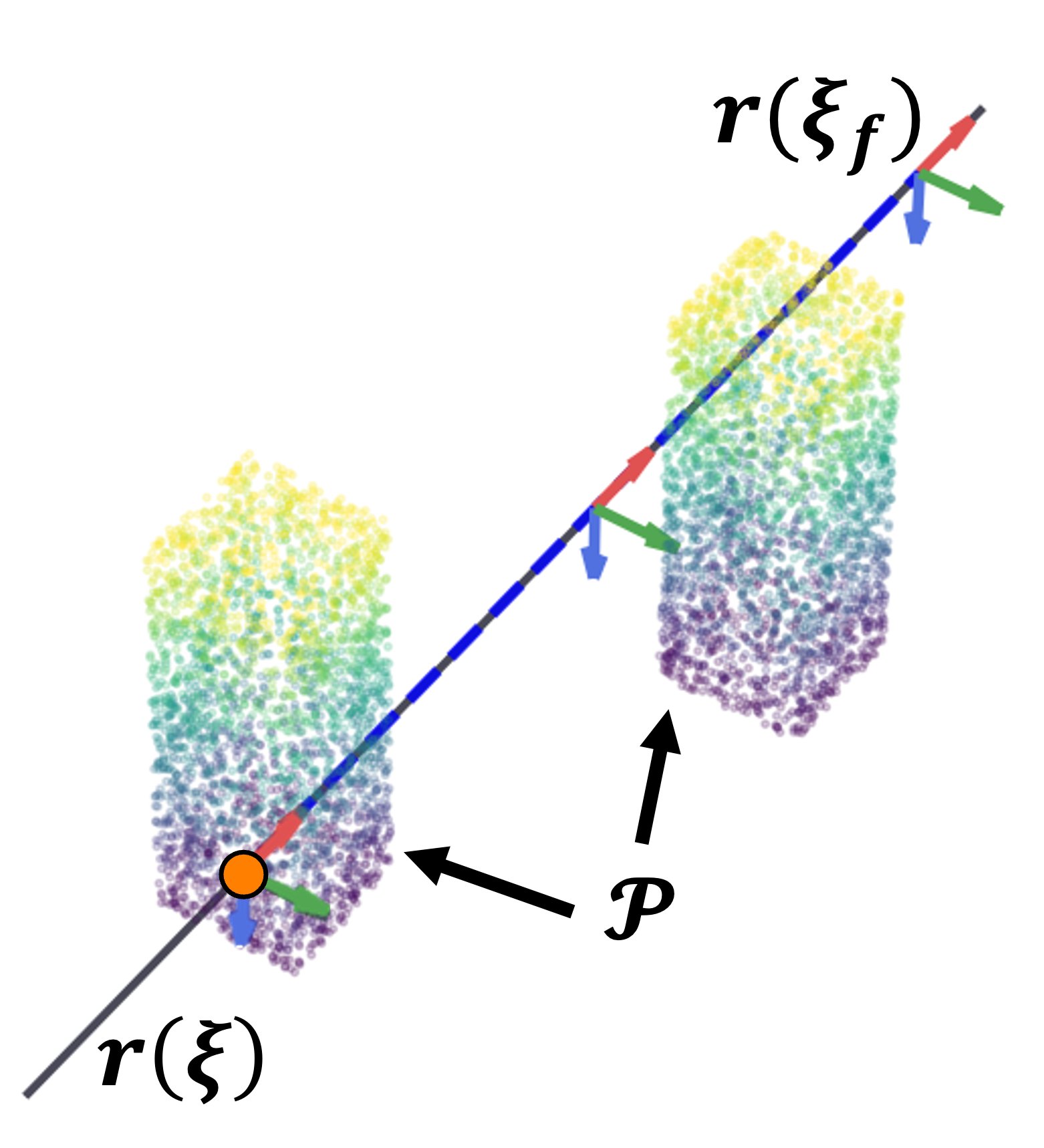}\label{fig:corridor_scenario}}
     \subfigure[]{\includegraphics[width=0.26\linewidth]{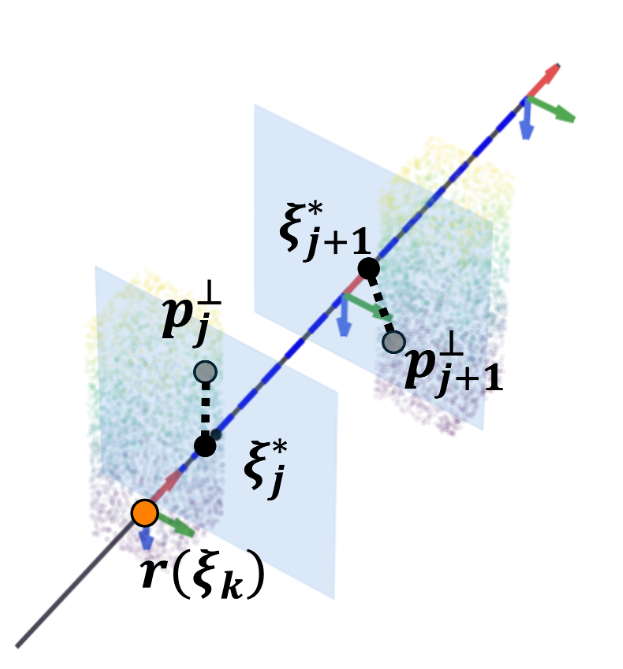}\label{fig:corridor_construction}}
     \subfigure[]{\includegraphics[width=0.26\linewidth]{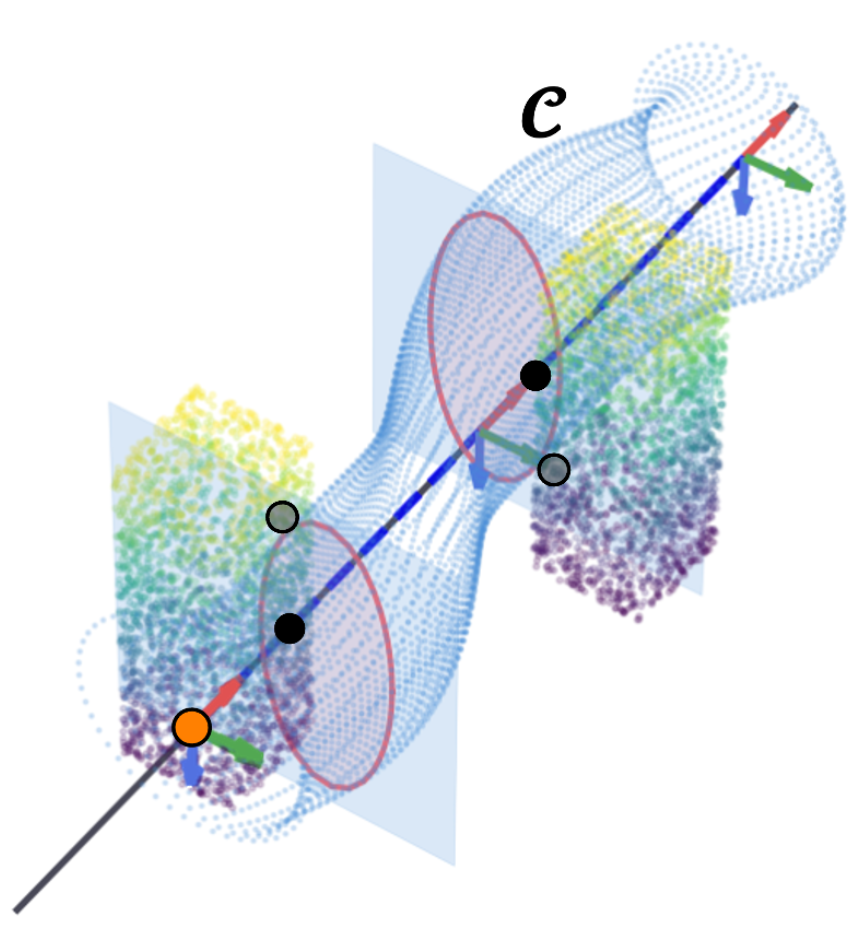}\label{fig:corridor_example}}
     \subfigure[]{\includegraphics[width=0.14\linewidth]{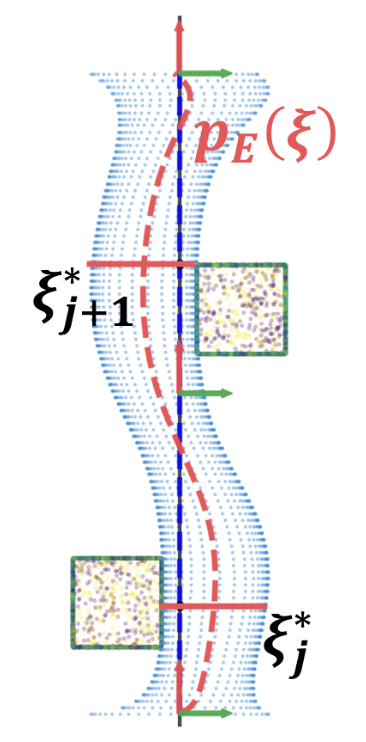}\label{fig:corridor_example_topdown}}
    \vspace{-5pt}
    \caption{(a) Example scenario encountered as the UAV (orange dot) tracks the reference $\bm{r}(\xi)$ while avoiding obstacles. (b) Illustration of the obstacle decomposition used in corridor generation process for $2$ sampled obstacles in the pointcloud. (c) Visualized safe set $\mathcal{C}$ along the interval $\mathcal{I}$, along with the elliptical cross-sections for each example obstacle point. (d) Top down view of the same corridor along with the corridor center line.}
    \label{fig:corridor_gen}
    \vspace{-15pt}
\end{figure*}

To ensure the UAV remains within obstacle-free space, we define the safe corridor $\mathcal{C}$ as a tube of varying elliptical cross-section swept along $\bm{r}(\cdot)$ in the Bishop normal plane, the process of which is illustrated in Fig.~\ref{fig:corridor_gen}. At each $\xi$, the cross-section is an axis-aligned ellipse with shaping matrix $\bm{E}(\xi) \in S_{++}^2$ and center offset $\bm{p}_E(\xi)\in \mathbb{R}^2$, both of which vary continuously along the path to conform to the local  obstacle geometry. For the purposes of tractability, the corridor is defined over a local interval $\mathcal{I} = [\xi_k,\, \xi_f]$, where $\xi_f = \min(\xi_k + s^+, s_r)$  and $s^+$ is the corridor horizon length, and is recomputed at every MPCC timestep in a receding-horizon fashion.

As discussed in Sec.~\ref{subsec:hocbf_prelim}, $\mathcal{C}$ is defined as the 0-superlevel set of a continuously differentiable function $h$:
\begin{equation}\label{eq:cbf_formulation}
    h(\bm{z}) = 1 - \left\|\hat{\bm{\epsilon}}^c(\bm{p}, 
    \xi) - \bm{p}_E(\xi)\right\|^2_{\bm{E}(\xi)}.
\end{equation}
Note that $\bm{\epsilon}^c(\bm{p}, \xi)$ is the contour error \eqref{eq:contour_error} evaluated at the virtual progress state $\xi$ from the MPCC \eqref{eq:mpcc_ocp}. This evaluation is a valid safety estimate under Assumption~\ref{ass:lag_error}, ensuring $\xi \approx\xi^*$ and thus indexing approximately the closest normal plane to the UAV position $\bm{p}$. The construction of $\bm{E}(\xi)$ and $\bm{p}_E(\xi)$ over the interval $\mathcal{I}$ is detailed in the following section. The remainder of this section discusses the validity of the proposed $h(\cdot)$ as an HOCBF for the UAV dynamics \eqref{eq:uav_dynamics}. 

\begin{lemma}[HOCBF Validity]
The function $h(\bm{z})$ defined in~\eqref{eq:cbf_formulation} is a HOCBF of order $r=2$ for the UAV rigid body dynamics~ \eqref{eq:uav_dynamics}.
\end{lemma}

\begin{proof}
    The UAV MPCC augmented dynamics take the control-affine form $\dot{\bm{z}} = f(\bm{z}) + g(\bm{z})\bm{\mu}$, where  $\bm{z} = [\bm{p}^T, \bm{v}^T, \bm{q}^T, \xi, \nu]^T$,  $\bm{\mu} = [f_z, \bm{\omega}_{des}^T, \dot{\nu}]^T$, and:
    \begin{equation}
        f(\bm{z}) = \begin{bmatrix} \bm{v} \\ 
        \bm{g} \\ \bm{0}_{4\times 1} \\ \nu \\ 0 \end{bmatrix}, 
        g(\bm{z}) = \begin{bmatrix} 
        \bm{0}_{3 \times 1} & \bm{0}_{3 \times 3} & \bm{0}_{3\times 1} \\
        -\frac{1}{m}\bm{R}(\bm{q})\bm{z}_\mathcal{B} & \bm{0}_{3 \times 3} & \bm{0}_{3\times 1} \\
        \bm{0}_{4 \times 1} & \frac{1}{2}\Xi(\bm{q}) & \bm{0}_{4\times 1} \\
        0 & \bm{0}_{1 \times 3} & 0 \\
        0 & \bm{0}_{1 \times 3} & 1 
        \end{bmatrix} \nonumber
    \end{equation}
    Since $h(\cdot)$ depends on $\bm{z}$ only through $\bm{p}$ and $\xi$:
    \begin{equation}
            \nabla_{\bm{z}} h = [-\bm{w}^T \quad \bm{0}_{1\times 7} \quad \frac{\partial h}{\partial \xi} \quad 0]
    \end{equation}
    where $\bm{w}= \frac{\partial h}{\partial \bm{p}} =2\bm{N}_r\bm{E}\Delta\bm{p} \in \mathbb{R}^3$ and $\Delta\bm{p} = \hat{\bm{\epsilon}}^c - \bm{p}_E$. Since the non-zero entries of $\nabla_{\bm{z}}$ correspond only to rows in $g(\bm{z})$ that are exactly zero, it follows that:
    \begin{equation}
        L_g h(\bm{z}) = \nabla_{\bm{z}} h \cdot g(\bm{z}) = \bm{0}_{1\times(m+1)},
    \end{equation}
    confirming a relative degree $r \geq 2$ by Definition~\ref{def:relative_degree}. The first Lie derivative is then:
    \begin{equation}
            L_f h = \nabla_{\bm{z}} h \cdot f(\bm{z}) = -\bm{w}^T \bm{v} + \frac{\partial h}{\partial \xi}\nu.
    \end{equation}
   To compute $L_gL_fh(\bm{z})=\left(\nabla_{\bm{z}}L_fh(\bm{z})\right)\cdot g(\bm{z})$, we note that the only terms in $L_f h$ whose derivatives align with the non-zero rows of $g(\bm{z})$ are $\bm{v}$ and $\nu$. This yields:
    % \begin{equation}
    % \frac{\partial L_f h}{\partial \bm{v}} = -\bm{w}^T,  \qquad \frac{\partial L_f h}{\partial \nu} = \frac{\partial h}{\partial \xi},
    % \end{equation}
    % and therefore:
    \begin{equation}\label{eq:LgLfh}
    L_g L_f h(\bm{z}) = \left[\frac{1}{m}\bm{w}^T 
    \bm{R}(\bm{q})\bm{z}_\mathcal{B}, \quad \bm{0}_{1\times 3}, \quad 
    \frac{\partial h}{\partial \xi}\right].
    \end{equation}
    Simultaneous vanishing of both terms in \eqref{eq:LgLfh} requires physically degenerate conditions. The first term is zero only if the UAV is centered on $\bm{P}_E(\xi)$ or the thrust is parallel to the path tangent. Conversely, $\frac{\partial h}{\partial \xi}$ is non-zero for any regular curve, as it depends directly on the non-vanishing $\dot{\bm{r}}$. Thus, $L_gL_fh\not=\bm{0}$ in all practical flight regimes, confirming $r=2$ and the validity of $h$ as a second-order HOCBF. 
    % meaning the UAV is at the corridor center, or when the thrust direction $\bm{R}(\bm{q})\bm{z}_\mathcal{B}$ is fully parallel to the path tangent $\bm{t}_r$. The second term $\frac{\partial h}{\partial \xi}$ is trivially non-zero since it depends directly on an additive $\dot{\bm{r}}$ term which is non-zero for any regular curve. Therefore $L_g L_f h \neq  \bm{0}$ under any practical flight conditions, confirming $r = 2$  and the validity of $h$ as an HOCBF of order 2 by Definition~\ref{def:relative_degree}.
    % This is non-zero provided $\bm{w} \neq \bm{0}$, which fails only if the thrust axis $\bm{R}\bm{e}_3$ is orthogonal to the normal  plane projection $\bm{N}_r$. Thus $L_g L_f h \neq \bm{0}$, confirming relative degree $r=2$ and therefore that $h$ is a valid HOCBF.
\end{proof}
% \vspace{-5pt}
\begin{remark} The entries of \eqref{eq:LgLfh} corresponding to the angular velocity input $\bm{\omega}$ are zero, as the angular rates only enter \eqref{eq:cbf_formulation} at relative degree $r = 3$. However, they are indirectly filtered through $-\bm{w}^T \bm{R}(\bm{q})\bm{z}_\mathcal{B}/m$ in \eqref{eq:LgLfh}, since the quaternion $\bm{q}$ evolves under $\bm{\omega}$. We show in Sec.~\ref{sec:results} that this indirect filtering is sufficient for practical application. 
\end{remark}
% \vspace{-1pt}
% Given that the HOCBF defined in \eqref{eq:cbf_formulation} is relative degree $r=2$ for the UAV dynamics in \eqref{eq:uav_dynamics}, the full HOCBF constraint for this work can be expressed as: 
% \begin{equation}\label{eq:uav_hocbf_const}
%     \sup_{u \in \mathcal{U}} \Big(
%     L_f^2h(\bm{z})+L_gL_fh(\bm{z})\bm{\mu}\Big)
%      \geq -\bm{K}_\alpha\bm{\eta}_h(\bm{z}),
% \end{equation}
% where $\bm{K}_\alpha=\left[\alpha_0, \alpha_1\right]$ and $\bm{\eta}_h(\bm{z})=[h(\bm{z}), \dot{h}(\bm{z})]^T$. 
% With the HOCBF and associated constraint defined, we will now discuss the construction of $\mathcal{C}$.

\subsubsection{Construction of $\mathcal{C}$:} The corridor parameters $\bm{E}(\xi)$ and $\bm{p}_E(\xi)$ introduced in \eqref{eq:cbf_formulation} are computed following the differentiable corridor generation framework of~\cite{arrizabalaga2024corridor}, which formulates the problem as a volume maximization Linear Program (LP) over obstacle-free space. Specifically, the parameters $a(\cdot), b(\cdot), p_1(\cdot), p_2(\cdot)$ are represented as Chebyshev polynomial expansions over $\mathcal{I}$:
\begin{equation}
\begin{aligned}
    a(\xi) = \bm{\phi}(\xi; d)^T \bm{c}_a, \qquad
    b(\xi) = \bm{\phi}(\xi; d)^T \bm{c}_b, \\
    p_1(\xi) = \bm{\phi}(\xi; d)^T \bm{c}_{p1}, \quad
    p_2(\xi) = \bm{\phi}(\xi; d)^T \bm{c}_{p2},
\end{aligned}
\end{equation}
where $\bm{\phi}(\xi; d) \in \mathbb{R}^{d+1}$ is the Chebyshev basis vector  of degree $d$ and $\bm{c}_* \in \mathbb{R}^{d+1}$ are the corresponding  coefficient vectors.

To construct the corridor, let $\mathcal{P} = \{\bm{p}_j\}_{j=1}^M$ denote the pointcloud obtained from the UAV's onboard depth sensor while tracking $\bm{r}$ (see Fig.~\ref{fig:corridor_scenario}). Each point $\bm{p}_j \in \mathcal{P}$ is associated to its closest arc-length parameter on $\mathcal{I}$:
\begin{equation}
    \xi_j^* = \arg\min_{\xi \in \mathcal{I}}\norm{\bm{r}(\xi) - \bm{p}_j}_2,
\end{equation}
and projected onto the Bishop normal plane at $\xi_j^*$ (see Fig.~\ref{fig:corridor_construction}):
\begin{equation}\label{eq:obs_projection}
    \bm{p}^\perp_j = N_r^T(\xi_j^*)\left(\bm{p}_j - \bm{r}(\xi_j^*)\right) 
    \in \mathbb{R}^2.
\end{equation}
Note that $\bm{p}^\perp_*$ is precisely the contour error \eqref{eq:contour_error} evaluated at $\xi_j^*$ for each obstacle point, establishing a direct parallel between the obstacle projection and the UAV's own contour error used in~\eqref{eq:cbf_formulation}. 
% The arc-length mappings and projections are collected into  $\mathcal{P}^\xi = \{\xi_j^*\}_{j=1}^M$ and $\mathcal{P}^\perp = \{\bm{p}^\perp_j\}_{j=1}^M$. 
A bound $r_{\max}$ is used in the LP to prevent unbounded corridor growth in obstacle-free regions. The corridor coefficients are then found by solving the following convex LP~\cite{arrizabalaga2024corridor}:
\begin{align}
    \min_{\bm{c}_a, \bm{c}_b, \bm{c}_{p1}, \bm{c}_{p2}}  
        & \quad -V_{\mathcal{C}}\approx\sum_{i=1}^N \text{tr}(\bm{E}(\xi_i;a,b)) \label{eq:lp_cost}\\
    \text{s.t.} & \quad 
        a(\xi_i), b(\xi_i) \geq \frac{1}{r_{max}^2}, \quad \forall i \label{eq:lp_definite_const}\\
        & \quad \Delta_p(\bm{p}^\perp_j, \xi^*_j)^T \bm{E}(\xi^*_j; \cdot) \Delta_p(\bm{p}^\perp_j,\xi^*_j) \geq 1, \quad \forall j, \label{eq:lp_obs_free_const}
\end{align}
where $\Delta_p(\bm{p}^\perp_j, \xi^*_j)=\bm{p}^\perp_j - \bm{p}_E(\xi_j^*)$. The objective approximates the corridor volume, $V_\mathcal{C}$, through a discrete sum of $\mathrm{tr}(\bm{E})$ at $N$ sweep points. Minimizing $\mathrm{tr} (\bm{E})$ approximates maximizing the ellipse area since $a, b$ are the inverse squared semi-axes. The constraint \eqref{eq:lp_obs_free_const} is the 
complement of \eqref{eq:cbf_formulation}: obstacle contour projections must lie  \textit{outside} $\mathcal{C}$, while the HOCBF enforces the UAV's contour error remains \textit{inside}. 

% An example corridor is illustrated in Fig.~\ref{fig:corridor_example}, along with an illustration of the elliptical cross-section bounded by two obstacle samples. Fig.~\ref{fig:corridor_example_topdown} shows the swept elliptical volume's center moving along the trajectory as a function of $\xi$. 
As illustrated in Figs.~\ref{fig:corridor_example}-\ref{fig:corridor_example_topdown}, this optimization yields a continuous, safe tube where the elliptical cross-section dynamically transforms to separate free and occupied space. The resulting corridor center $\bm{P}_E(\xi)$ effectively snakes through the environment (orange line in Fig.~\ref{fig:corridor_example_topdown}), providing a differentiable centerline for the HOCBF that accounts for the local obstacle geometry. 

With the safe corridor $\mathcal{C}$ and its associated HOCBF $h(\cdot)$ fully defined, the remaining section discusses how to learn a policy $\pi_\theta$ which adapts $\bm{K}_\alpha$ online to balance safety and performance as the UAV operates in its environment. 

\subsection{Soft Actor-Critic for Parameter Adaptation}
The adaptation process can be modeled as a Markov Decision Process (MDP), $\mathcal{T}=(\mathcal{S}, \mathcal{A}, R, \mathcal{P}, \rho_0)$, and the Soft Actor Critic (SAC) \cite{haarnoja2019sac} algorithm is used to learn a policy for online adaptation of $\bm{K}_\alpha$. SAC learns by maximizing an objective that balances expected cumulative reward and entropy:
\begin{equation}\label{eq:sac_return}
    J_\pi = \mathop{\mathbb{E}}_{\bm{\tau} \sim \pi}\left[\sum_{k=0}^\infty \gamma^k \Big( R(\bm{s}_k, \bm{a}_k, \bm{s}_{k+1}) + \beta H(\pi_\sigma)\Big)\right],
\end{equation}
and trains its networks using the following loss functions:
\begin{align}\label{eq:sac_loss_functions}
    L(\bm{\sigma}, \mathcal{D}) &= \mathop{\mathbb{E}}_{\substack{\bm{s}_k\sim\mathcal{D} \\ \bm{a}_k\sim\pi_\sigma}} \left[-\min_{j=1,2} Q_{\phi_j}(\bm{s}_k,\bm{a}_k) + \beta\log\pi_\sigma(\bm{a}_k|\bm{s}_k) \right], \nonumber \\
    L(\bm{\phi}_i, \mathcal{D}) &= \mathop{\mathbb{E}}_{\bm{\zeta}_k \sim \mathcal{D}} \left[\left( Q_{\phi_i}(\bm{s}_k, \bm{a}_k)-y(r_k,\bm{s}_{k+1},d_k) \right)^2 \right],
\end{align}
where $Q_{\phi_i}$ are the critic networks and $y(\cdot)$ is their target function, computed from the received reward and the target value of the next state-action pair \cite{haarnoja2019sac}. Training is implemented following \cite{mohammad2025saccbf}.

The RL state is constructed from the predicted HOCBF values and their derivatives, along with path progress speed $\nu$, and the current gains $\bm{K}_{\alpha,k}$ sampled at $H$ uniformly spaced indices $\mathcal{I}_H$ over the MPC prediction horizon:
\begin{equation}\label{eq:sac_state}
    \bm{s}_k = \left[\left\{\bm{\eta}_h(\bm{z}_{i\mid k}, \bm{\mu}_{i\mid k}),\, 
    \ddot{h}(\bm{z}_{i\mid k}, \bm{\mu}_{i\mid k})\right\}_{i \in \mathcal{I}_H}, 
    \nu_{0\mid k}, \bm{K}_{\alpha,k} \right].
\end{equation}
This state formulation provides the agent with a safety margin profile over the horizon rather than a single measurement. 

The action $\bm{a}_k=\Delta\bm{K}_\alpha = [\Delta\alpha_0,\Delta\alpha_1]$ is defined as the desired change in the HOCBF gain at step $k$, such that the current gain is determined cumulatively by $\bm{K}_{\alpha,k} = \bm{K}_{\alpha, 0} + \sum_{i=1}^{k-1} \bm{a}_{i}$. In this work, the adaptive gains $\bm{K}_\alpha=[\alpha_0, \alpha_1]$ are constrained to the interval $[\alpha^-, \alpha^+]$, the selection of which is discussed further in Sec.~\ref{sec:results}.
% The action $\bm{a}_k$ is defined as the desired change in the HOCBF gain $\Delta\bm{K}_\alpha$ at step $k$. $\bm{K}_\alpha$ is then determined cumulatively as follows:
% % The action is the desired change in gain vector $\Delta\bm{K}_\alpha$ such that:
% \begin{equation}
%     \bm{K}_{\alpha,k+1} = \bm{K}_{\alpha, 0} + \sum_{i=1}^k \bm{a}_{i},
% \end{equation}
% % \begin{equation}
% %     \bm{a}_k = [\Delta\alpha_0, \Delta\alpha_1]^T \in [\Delta \alpha^-,  \Delta \alpha^+]^2,
% % \end{equation}
% where $\bm{a}_k= \Delta \bm{K}_\alpha =[\Delta\alpha_0, \Delta\alpha_1]$ defines the discrete gain adjustments and $\bm{K}_{\alpha, 0}$ denotes the initial HOCBF gain. In this work, the adaptive gains $\bm{K}_{\alpha}=[\alpha_0, \alpha_1]$ are constrained on the interval $\alpha_0, \alpha_1 \in [\alpha^-, \alpha^+]$, whose selection is discussed further in Sec.~\ref{sec:results}.

The reward function is formulated as follows:
\begin{equation}\label{eq:reward}
    R(\cdot) = w_\nu r^\nu - w_h r^h - w_\alpha r^{\Delta} - 
    w_b r^b - w_z r^z,
\end{equation}
where $w_\nu, w_h, w_\alpha, w_b, w_z \in \mathbb{R}^+$ are scalar weights.  The progress term $r^\nu = \mathrm{clip}(\nu, 0, \nu^+)$ rewards selecting $\bm{K}_\alpha$ which permit forward traversal along $\bm{r}$. The term $r^h$ penalizes gain selections that result in HOCBF constraint violations 
% \eqref{eq:uav_hocbf_const}
over the horizon:
\begin{equation}
    r^h = \sum_{i=0}^{H} \min\left(
    \ddot{h} + \bm{K}_{\alpha}\bm{\eta},\; 0\right),
\end{equation}
which is zero when all constraints are satisfied and negative proportional to  the violation magnitude otherwise. The term $r^\Delta =  \|\Delta\bm{K}_\alpha\|$ serves as an input regulation term which penalizes overly large gain adjustments. Lastly, the bounds penalty:
\begin{equation}
    r^b = \|\min(\bm{K}_\alpha - \alpha^-, 0)\|^2 + 
    \|\max(\bm{K}_\alpha - \alpha^+, 0)\|^2,
\end{equation}
softly enforces $\bm{K}_\alpha \in [\alpha^-, \alpha^+]^2$, ensuring  $\pi_\theta$ learns to operate within the prescribed gain limits. Finally,  $r^z$ is a binary penalty that is $1$ when the  MPCC solver fails to find a feasible solution at the current step $k$, guiding the policy away from gain selections that induce solver infeasibility.
% !TEX root = ICRA2020_runtime.tex
\section{Results}\label{sec:results}

\subsection{Simulation}\label{sec:simulation}
\begin{figure*}[t!]
    \centering
     \subfigure[]{\includegraphics[width=0.29\linewidth]{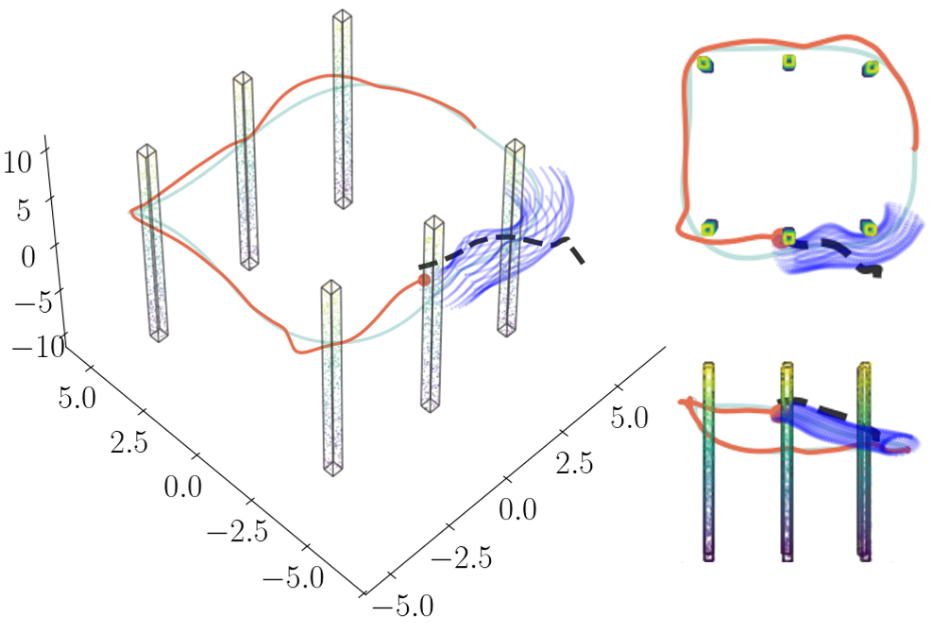}\label{fig:3d_pillar_scenario}}
     \subfigure[]{\includegraphics[width=0.26\linewidth]{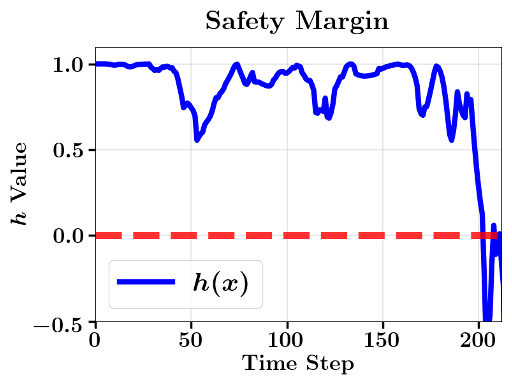}\label{fig:3d_pillar_cbf}}
     \subfigure[]{\includegraphics[width=0.43\linewidth]{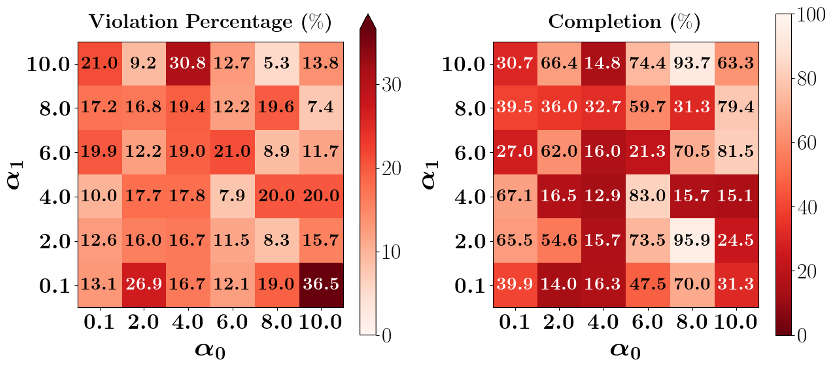}\label{fig:sweep_pillar}}
    \caption{Simulation results for the 3D Pillar environment. (a) Illustration of the 3D pillar environment along with a trial run using static $\bm{K}_\alpha$. (b) Barrier value over the course of the tracking task.}
    \label{fig:3d_pillar_wo_sac}
\end{figure*}

\begin{figure*}[t!]
    \centering
     \subfigure[]{\includegraphics[width=0.3\linewidth]{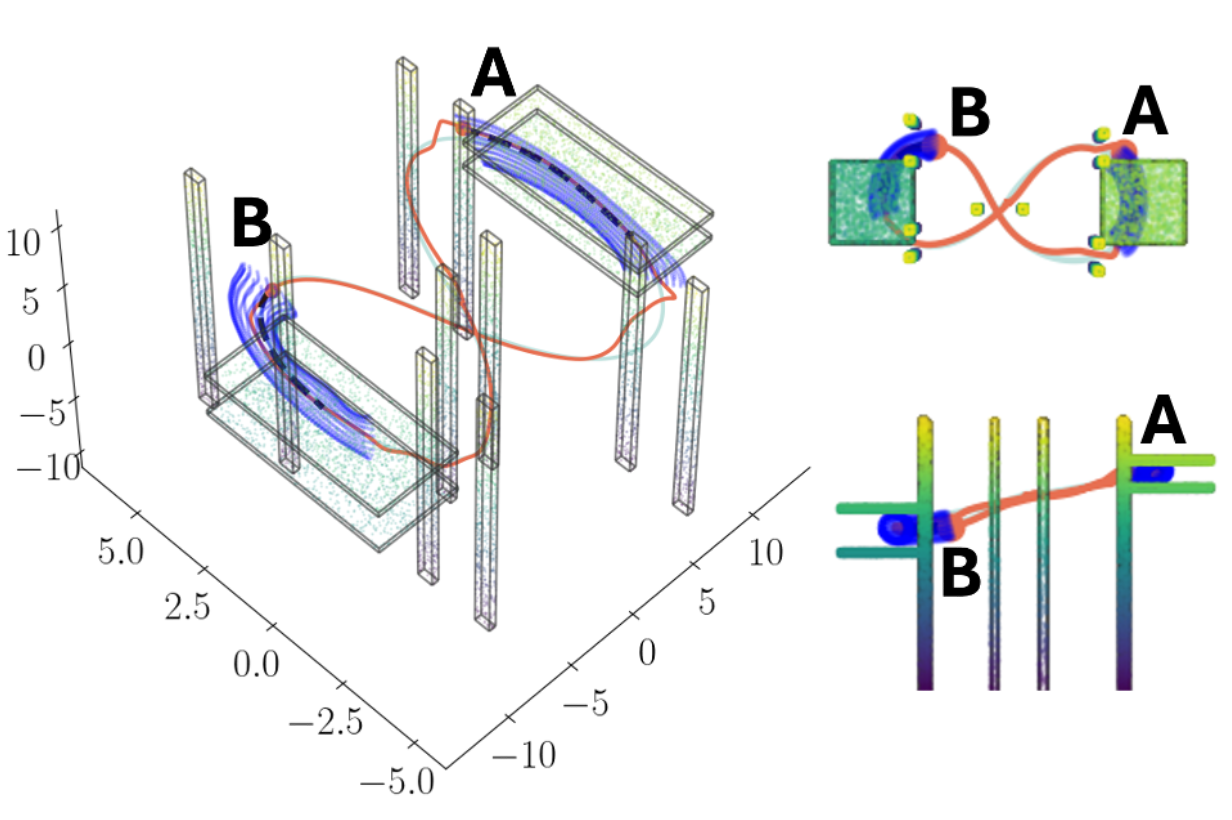}\label{fig:figure8_scenario}}
     \subfigure[]{\includegraphics[width=0.24\linewidth]{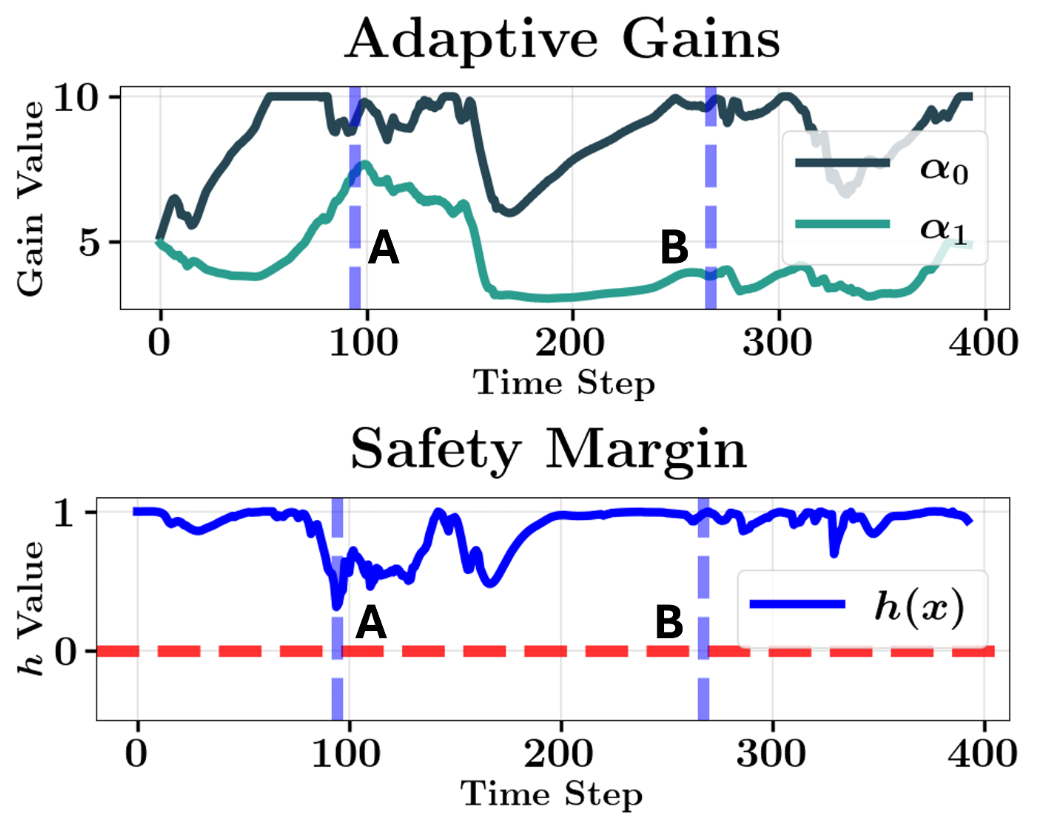}\label{fig:figure8_cbf_gains}}
     \subfigure[]{\includegraphics[width=0.44\linewidth]{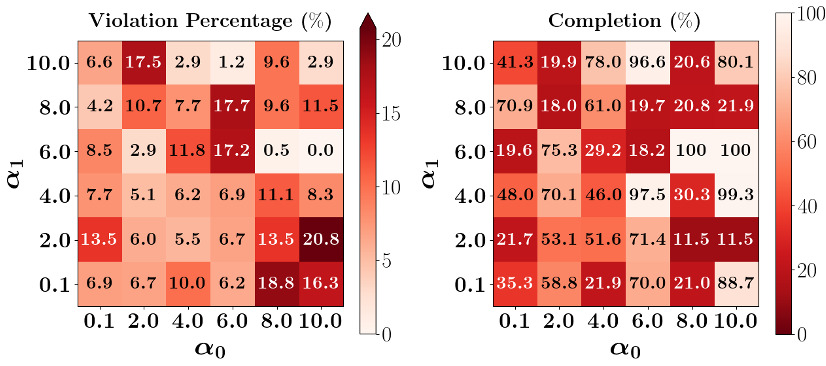}\label{fig:sweep_figure8}}
    \caption{Simulation results for the Figure-8 environment. (a) Illustration of the Figure-8 environment along with a trial run using SAC $\bm{K}_\alpha$ adaptation. (b) Barrier value and associated gains over the course of the tracking task.}
    \label{fig:figure8_with_sac}
    \vspace{-10pt}
\end{figure*}

\begin{figure}
    \centering
    \includegraphics[width=0.98\linewidth]{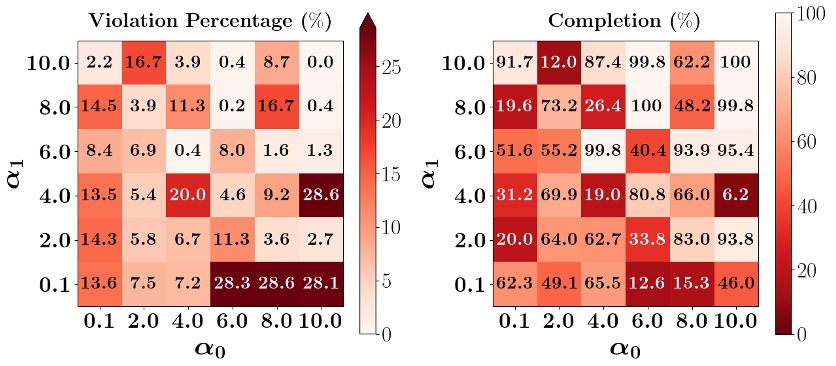}
    \caption{Parameter sweep results for the 3D Cuboid environment (Fig.~\ref{fig:intro}).}
    \label{fig:sweep_cuboid}
    \vspace{-15pt}
\end{figure}

The proposed framework was validated in simulation and compared against a baseline MPCC with static HOCBF gains. The UAV is controlled via the MPCC formulation in~\eqref{eq:mpcc_ocp} to track predefined trajectories in $SE(3)$. The resulting OCP is solved using ACADOS \cite{Verschueren2021} in Python with a horizon of $40$ nodes over a $2.5s$ window.

To train the SAC policy $\pi_\theta$, we generated a suite of $5$ OpenAI Gym environments featuring unique trajectories and obstacle distributions to promote generalized feature extraction. Training was parallelized for simultaneous experience collection across these environments. The policy state $\bm{s}_k$ is constructed as in \eqref{eq:sac_state} from $H=10$ equidistant nodes sampled along the receding horizon. Based on empirical feasibility analysis, the HOCBF gain adaptation bounds were constrained to $\alpha \in [0.1, 10.0]$, with the policy initialized at the midpoint $\bm{K}_\alpha=[5.0, 5.0]$. The safety corridor $\mathcal{C}$ is computed over a receding horizon with $s_r=4$m.

% across these environments to provide the policy with diverse transition data simultaneously. States were sampled from $10$ evenly sampled nodes along the horizon. Based on empirical feasibility analysis, the adaptation bounds for the HOCBF gains were set to $\alpha \in [0.1, 10.0]$. The policy is initialized with $\bm{K}_\alpha=[5.0, 5.0]$, the midpoint of the admissible range. Finally, the safety corridor $\mathcal{C}$ is generated over a receding horizon with a maximum look-ahead of $s_r = 4m$.

\subsubsection{HOCBF Gain Sweep Analysis}
To characterize the sensitivity of the HOCBF gains, a grid sweep was conducted over the admissible range $\alpha_i \in [0.1, 1.0]$. Each parameter combination was evaluated over 10 trials in three distinct environments: 3D Cuboid (Fig.~\ref{fig:intro}), 3D Pillar (Fig.~\ref{fig:3d_pillar_scenario}), and Figure-8 (Fig.~\ref{fig:figure8_scenario}). We consider two primary performance metrics: 1) \textit{Violation Percentage} -- the fraction of total simulation steps where ($h(\bm{x})< 0$), and 2) \textit{Completion Rate} -- the normalized distance traveled along the reference trajectory before a terminal collision or solver infeasibility.

The results, illustrated in Figs.~\ref{fig:sweep_pillar}, \ref{fig:sweep_figure8} and \ref{fig:sweep_cuboid}, demonstrate that MPCC performance is highly sensitive to the selection of HOCBF gains. Notably, no single parameter combination was found to generalize effectively across all three evaluation environments. While a ``middle-ground'' parameterization of $\alpha_0=10, \alpha_1=6$ achieved high completion rates in the 3D Cuboid ($95.4\%$) and Figure-8 scenarios ($100\%$), the same gains in the 3D Pillar environment resulted in an average trajectory completion of only $81.5\%$. Furthermore, the data reveals that a $100\%$ completion does not strictly imply a violation-free trajectory. For instance, the ($6.0,8.0$) configuration in the 3D Cuboid environment achieved $100\%$ completion but still incurred intermittent barrier violations.

Another notable result is demonstrated in comparing the 3D Cuboid and 3D Pillar environments. Despite sharing an identical reference trajectory, the differing obstacle distributions necessitated vastly different optimal gains. For instance, while $\alpha_0=6, \alpha_1=8$ yielded a perfect success rate in the 3D cuboid world, the 3D Pillar scenario required $\alpha_0=8.0, \alpha_1=2.0$ for the best performance. Even still, those two parameterizations fail to keep the violation percentage to $0$. 

Overall the results suggest that the optimal HOCBF gains are highly sensitive to the specific local geometry of the operating environment. While higher values of $\alpha_0$ trended toward improved performance by relaxing the HOCBF constraint, the relationship is non-monotonic, as $\alpha_0=10$ for the 3D Pillar world demonstrated poor performance for all $\alpha_1$ values. This lack of a universal static gain across all environments underscores the necessity for the proposed policy $\pi_\theta$ for HOCBF gain tuning. 

\subsubsection{Environment Case Studies}
To evaluate the proposed framework, the trained SAC policy was deployed across all evaluation environments for $10$ trials each after training, achieving a $100\%$ success rate without any safety violations.

We first demonstrate the non-universality of static HOCBF parameterizations by deploying $\alpha_0=10, \alpha_1=6$ to the 3D Pillar environment (Fig.~\ref{fig:3d_pillar_wo_sac}). We choose this configuration because it performs well in both the 3D Cuboid and Figure-8 environments (Figs.~\ref{fig:sweep_cuboid},~\ref{fig:sweep_figure8}). As shown in Fig.~\ref{fig:3d_pillar_scenario}, this static parameterization leads to solver infeasibilities as the system tracks the reference trajectory, resulting in a safety violation (Fig.~\ref{fig:3d_pillar_cbf}) and eventual collision. This failure is visually evident as the MPC horizon (dashed black) is forced to exit the safety corridor to maintain dynamic feasibility.

We next evaluate the full SAC-based adaptive approach in the Figure-8 environment (Fig.~\ref{fig:figure8_with_sac}). As illustrated in Fig.~\ref{fig:figure8_cbf_gains}, as the UAV approaches the narrow corridor at \textbf{A}, the value of $h(\cdot)$ decreases. In response, the policy reduces $\alpha_1$ to maintain feasibility within the narrowing corridor. This effect is less pronounced at \textbf{B}, likely due to the lower thrust required to descend into the corridor. Throughout both cluttered regions, the policy maintains generally lower values for both $\alpha_0$ and $\alpha_1$. This behavior effectively ``shrinks'' the admissible safety region and, consequently, the admissible control set, forcing the UAV to track the reference trajectory more tightly when the obstacle geometry is most restrictive. 

Another notable observation arises from the statistical analysis of the gain adaptation. For the Figure-8 mission, the adapted gains yielded a mean of $\bar{\alpha}_0=9.01$ ($\sigma=1.29$) and $\bar{\alpha}_1=4.56$ ($\sigma = 1.01$) over the $10$ trials. While the static sweep (Fig.~\ref{fig:sweep_figure8}) indicated that the neighborhood of $\alpha_0=8, \alpha_1=6$ and $\alpha_0=10, \alpha_1=4$ contained several successful configurations, it also revealed a sharp performance drop at $\alpha_0=8, \alpha_1=4$ where completion rates drop significantly. Despite the proximity to this sensitive region, the SAC policy maintained a $100\%$ success rate across all $10$ simulated trials. This suggests that while certain gain values may be globally risky for a static controller, the adaptive policy is able to leverage them locally to improve performance when the environment requires. 

Finally, a representative case for the 3D Cuboid environment is also shown in Fig.~\ref{fig:intro}, illustrating how the policy consistently modulates the HOCBF gains $\bm{K}_\alpha$ to maintain safety and feasibility of the MPCC. 

\subsection{Experiments}\label{sec:experiments}
\begin{figure}[th!]
    \centering
    \includegraphics[width=0.9\linewidth]{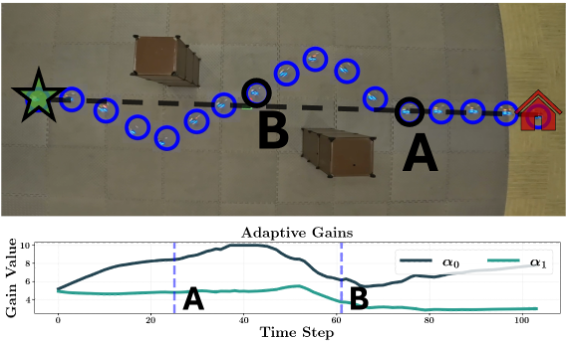}
    \caption{(Top) Crazyflie navigating through an environment using the HOCBF-enabled MPCC (Bottom) $\bm{K}_\alpha$ adaptation plots during navigation.}
    \label{fig:experiment}
    \vspace{-10pt}
\end{figure}

The proposed framework was further validated on a Bitcraze Crazyflie 2.1 quadrotor (Fig.~\ref{fig:experiment}), controlled by an offboard base station, with the controller tuned to accentuate the sensitivity of the HOCBF adaptation. As the UAV approaches the first obstacle at \textbf{A}, the policy increases $\alpha_0$, expanding the admissible control set as the UAV makes a high speed evasive maneuver. In contrast, the UAV approached the second obstacle at \textbf{B} more directly, causing both $\alpha_0$ and $\alpha_1$ to lower in order to constrict the control set, slowing the UAV down as it performed another evasive maneuver. These results demonstrate the ability of the proposed approach to successfully translate to real-world deployment on hardware.
% The proposed approach was further validated on a Bitcraze Crazyflie, as shown in Fig.~\ref{fig:experiment}. Using the adaptation policy, the proposed HOCBF-enabled MPCC was able to safely navigate the Crazyflie through the environment while maintaining a safe distance from the intermediate obstacles. The $\bm{K}_\alpha$ adaptation plot is also shown shown with points of interest labeled. As the UAV approaches the first obstacle, $\alpha_0$ increases in anticipation (for some reason?). As the system approaches the second obstacle on a collision course this time, $\alpha_0$ and $\alpha_1$ drop, restricting the feasible inputs and pushing the system aggressively away to preserve safety.

% !TEX root = ICRA2020_runtime.tex

\section{Conclusions and Future Work} \label{sec:conclusion} 
In this work, we presented a novel HOCBF-enabled MPCC framework for UAV systems, leveraging receding-horizon free-space corridors to enforce safety constraints for obstacle avoidance. We further extended our prior SAC-based CBF parameter adaptation framework to the HOCBF setting and demonstrated its effectiveness through both simulation and experimental case studies.

Future work will focus on deploying the framework in unknown environments by integrating it with a receding-horizon trajectory generator, as well as extending the approach to handle dynamic obstacles. Additionally, we aim to strengthen the theoretical guarantees of the proposed method, particularly with respect to recursive feasibility and stability under adaptive gain modulation.
\section{Acknowledgements}
This work was supported by DARPA YFA \#D25AC00371 and NSF award \#2616134.

% \newpage

% \FloatBarrier
%%%%%%%%%%%%%%%%%%%%%%%%%%%%%%%%%%%%%%%%%%%%%%%%%%%%%%%%%%%%%%%%%%%%%%%%%%%%%%%%

\bibliographystyle{IEEEtran}
% \bstctlcite{IEEEexample:BSTcontrol}
\bibliography{library}

\end{document}